%% file: main.tex
\documentclass[letterpaper]{article} % DO NOT CHANGE THIS
\usepackage{aaai2027}  % DO NOT CHANGE THIS
\usepackage[hyphens]{url}  % DO NOT CHANGE THIS
\usepackage{graphicx} % DO NOT CHANGE THIS
\usepackage{natbib}  % DO NOT CHANGE THIS AND DO NOT ADD ANY OPTIONS TO IT
\usepackage{caption} % DO NOT CHANGE THIS AND DO NOT ADD ANY OPTIONS TO IT
\usepackage{algorithm}
\usepackage{algorithmic}

\usepackage{newfloat}
\usepackage{listings}
\DeclareCaptionStyle{ruled}{labelfont=normalfont,labelsep=colon,strut=off} % DO NOT CHANGE THIS
\floatstyle{ruled}
\newfloat{listing}{tb}{lst}{}
\floatname{listing}{Listing}

\usepackage{booktabs}

\usepackage[caption=false,font=footnotesize,labelfont=rm,textfont=rm]{subfig}
\usepackage{subcaption}
\usepackage[american]{babel}
\usepackage{microtype}
\usepackage{multirow}
\usepackage{booktabs}

\usepackage{bm}

\usepackage{amsmath}
\usepackage{amssymb}

\newcommand{\x}{{\bm x}}

\newcommand{\g}{{\bm g}}

\newcommand{\h}{{\bm h}}

\newcommand{\X}{{\bm X}}

\newcommand{\q}{{\bm{q}}}
\newcommand{\A}{{\bm{a}}}
\usepackage{pifont}
\usepackage{multirow}
\usepackage[export]{adjustbox}
\usepackage{color}
\usepackage{colortbl}
\usepackage{lipsum}
\usepackage{pifont}
\usepackage{bbding}
\usepackage[dvipsnames]{xcolor}
\usepackage{array}

\usepackage[capitalize]{cleveref}
\usepackage{float}
\crefname{section}{Sec.}{Secs.}
\Crefname{section}{Section}{Sections}
\Crefname{table}{Table}{Tables}
\crefname{table}{Tab.}{Tabs.}
\definecolor{red}{RGB}{255,0,0}
\definecolor{blue}{RGB}{0,0,255}
\definecolor{green}{RGB}{0,255,0}
\definecolor{mygray}{gray}{.9}
\definecolor{mygray2}{gray}{.5}
\definecolor{mywarning}{RGB}{233,144,61}
\definecolor{mygreen}{RGB}{93,174,86}
\definecolor{codefunc}{RGB}{73,122,234}

\definecolor{mygreen}{RGB}{0,154,85}
\definecolor{myy}{RGB}{126,95,0}
\definecolor{myred}{RGB}{212,121,116}
\definecolor{myblue}{RGB}{184, 134, 73}
\definecolor{mynewgreen}{RGB}{113,188,169}
\definecolor{mypurple}{RGB}{123,104,238}
\colorlet{R1}{myblue}
\colorlet{R2}{mypurple}
\colorlet{R3}{myred}
\colorlet{R6}{mypurple}
\definecolor{mycite}{RGB}{73,123,184}
\colorlet{cite}{mycite}

\title{Response-Aware Trigger Injection for MLLM Copyright Tracking}
\author{Chengwei Xia$^1$, Fan Ma$^2$, Ruijie Quan$^2$, Honglei Miao$^1$, and Kun Zhan$^{1,\star}$}
\affiliations{1. School of Artificial Intelligence, Lanzhou University\\
2.  College of Artificial Intelligence, Zhejiang University}
\begin{document}
\maketitle

\input{body}
\bibliography{main}
\clearpage
\input{X_suppl}
\end{document}

%% file: body.tex
\begin{abstract}
Multimodal large language models (MLLMs) are increasingly fine-tuned for domain-specific applications, but such customization makes it challenging to trace the origin and verify the ownership of derivative models.
Existing copyright tracking methods typically optimize triggers by adversarially updating the entire model, without considering the heterogeneous functional roles of different layers and parameters. Such global optimization may introduce perturbations unrelated to stable response mechanisms, weakening the association between triggers and transferable model behaviors. We observe that trigger inheritance is closely related to the functional components responsible for ownership-related responses, which provide more stable carriers for provenance information across derivative models.
% Existing copyright tracking methods typically optimize triggers by adversarially updating the entire auxiliary model without distinguishing the heterogeneous functional roles of its layers and parameters. Such updates introduce response-irrelevant perturbation directions, providing only a coarse approximation of model adaptation and limiting trigger transferability. We observe that ownership triggers rely on response functions broadly shared across multimodal tasks, making these reusable functions a natural structural prior for trigger inheritance.
Based on this observation, we propose OriginTrace, a hierarchical trigger learning framework for provenance tracking of derivative MLLMs. OriginTrace first establishes general response awareness at the layer level by measuring each layer's consistent contribution to diverse multimodal responses. It then establishes trigger response awareness at the parameter level through a trigger response-aware score, localizing parameters that respond strongly to trigger inputs within the selected layers. Adversarial trigger optimization is restricted to this hierarchical response-aware subset, encouraging the generated triggers to remain robust to behaviorally relevant model changes after adaptation.
Extensive experiments across diverse MLLM architectures and specialized adaptations demonstrate that OriginTrace achieves robust black-box provenance tracking while reducing false activations on unrelated models.
\end{abstract}

\section{Introduction}
\begin{figure}[!t]
\centering
\includegraphics[width=\linewidth]{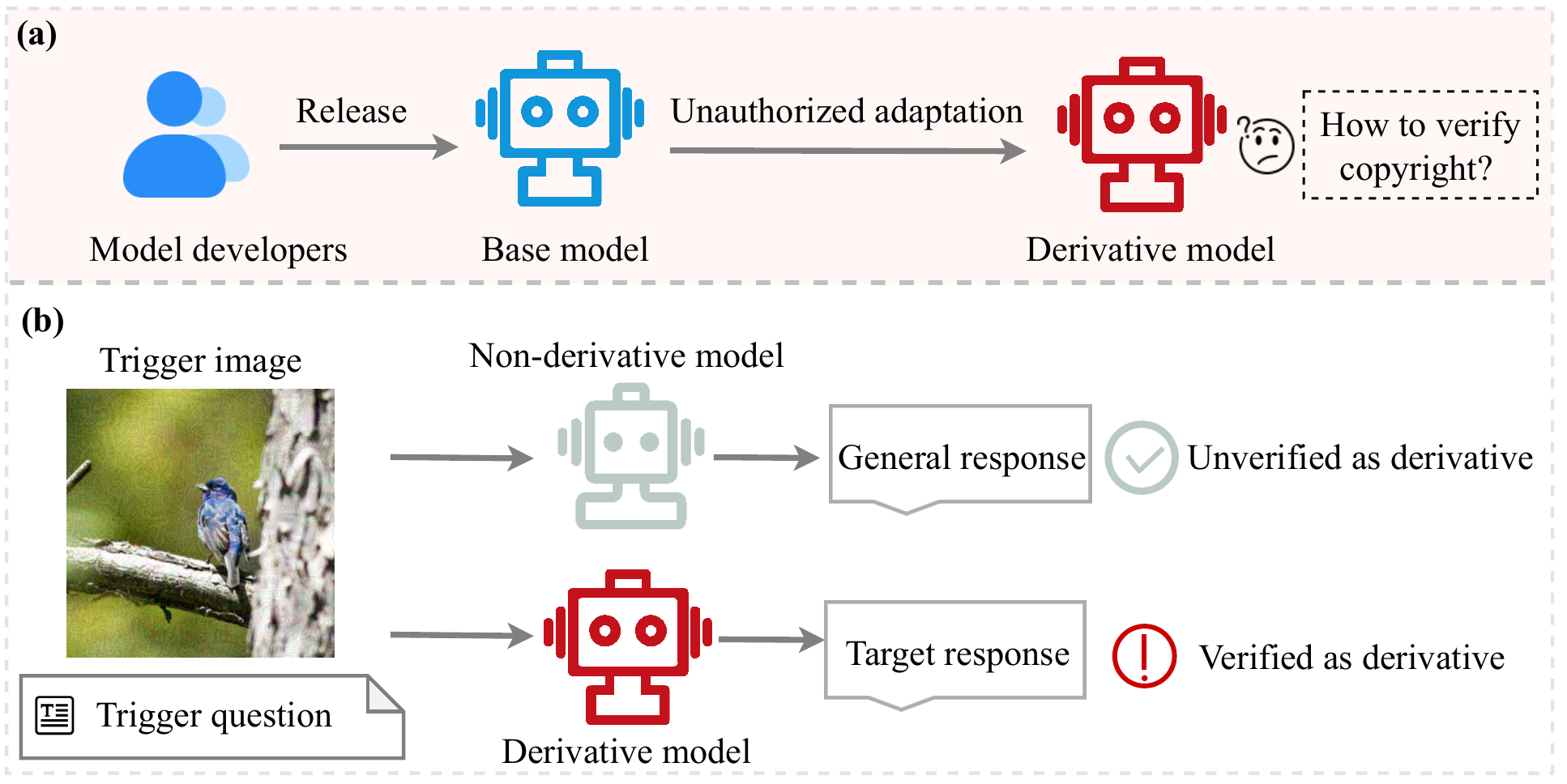}
\caption{Motivation of copyright tracking. (a) MLLMs can be adapted into unauthorized derivative models, motivating black-box copyright tracking. (b) Black-box copyright verification uses copyright triggers to identify derivative models. 
% (c) Layer interventions reveal broad and consistent behavioral contributions across multimodal tasks, motivating hierarchical optimization over shared functional layers and trigger relevant parameters.}
}
\label{motivation}
\end{figure}

Multimodal large language models (MLLMs) have become general-purpose foundation models that can be efficiently adapted to diverse specialized applications~\cite{li2023llavamed,bin2024gallerygpt,shi2024math}.
However, the same flexibility that enables rapid customization also introduces a fundamental challenge: once an MLLM is fine-tuned into a derivative model, its original provenance and ownership become increasingly difficult to verify as in Figure~\ref{motivation}(a). Then, reliable tracking of derivative MLLMs is essential for establishing model lineage and protecting intellectual property rights.
% However, the same flexibility that accelerates model reuse and innovation also introduces a critical challenge: once an MLLM is fine-tuned into a derivative model, its original ownership and provenance become increasingly difficult to verify. As model customization becomes increasingly prevalent, reliable tracking of derivative MLLMs is essential for establishing model lineage and protecting intellectual property rights.% Driven by recent advances in large language models (LLMs) \cite{brown2020language,team2024gemma,team2026qwen3}, multimodal large language models (MLLMs) \cite{zhu2023minigpt,liu2024improved,wang2024qwen2} typically built upon a vision encoder and LLM architecture have achieved remarkable performance across diverse multimodal tasks. 
% MLLMs can be readily adapted into derivative models for specific tasks \cite{li2023llavamed,bin2024gallerygpt,shi2024math}. However, this flexibility also enables malicious users to commercialize adapted models while falsely claiming ownership \cite{wang2025tracking,xia2026agdi}, as shown in Figure~\ref{motivation}(a). Then, tracking and verifying the origin of derivative MLLMs is an urgent research problem.

% Existing intrusive methods embed backdoors through additional model training, which may compromise model utility~\cite{gu2022watermarking,christ2024provably,xu-etal-2024-instructional}, while approaches requiring internal model access are incompatible with black-box verification scenarios~\cite{sevastjanova2022lmfingerprints,zhang2025reef}. More recently, PLA~\cite{wang2025tracking} and AGDI~\cite{xia2026agdi} generate verifiable triggers through adversarial optimization by treating the trigger image as a learnable tensor, as illustrated in Figure~\ref{motivation}(b). However, these methods optimize over the entire auxiliary model, assuming that all parameters contribute equally to trigger inheritance. Such global perturbations may introduce irrelevant directions and weaken the association between triggers and stable model behaviors, limiting their effectiveness on adapted derivative models.

Existing intrusive methods embed backdoors through additional model training, which may compromise model utility~\cite{gu2022watermarking,christ2024provably,xu-etal-2024-instructional}, while approaches requiring internal model access are incompatible with black-box verification scenarios~\cite{sevastjanova2022lmfingerprints,zhang2025reef}. More recently, PLA~\cite{wang2025tracking} and AGDI~\cite{xia2026agdi} generate verifiable triggers through adversarial optimization by treating the trigger image as a learnable tensor, as illustrated in Figure~\ref{motivation}(b). To approximate the unknown changes caused by model fine-tuning, these methods adversarially update the entire auxiliary model without explicitly distinguishing the functional roles of different layers and parameters. The resulting global perturbations may introduce irrelevant directions and weaken the association between triggers and stable model behaviors, reducing trigger effectiveness on adapted derivative models.

% Recent studies indicate~\cite{liu2026all,guo2025hide} that certain layers within MLLMs exhibit high similarity during specific multimodal domain adaptation, and modifications on these layers produce highly consistent effects across different multimodal variants. This phenomenon suggests that a subset of MLLM layers maintains internal stability during specific adaptation, or equivalently, exhibits intrinsic commonalities across multimodal modifications. As shown in Figure~\ref{motivation} (c), embedding triggers within these stable layers provides a novel perspective for designing robust copyright tracking mechanisms that survive derivative fine-tuning.

% Unlike conventional trigger optimization that treats the model as a homogeneous parameter space, we observe that trigger inheritance is highly related to the functional location where the target response is encoded. Recent studies further suggest that some layers in MLLMs maintain consistent functional roles across multimodal adaptations~\cite{liu2026all,guo2025hide}. Motivated by these observations, we hypothesize that response-relevant layers provide more reliable carriers for provenance information than arbitrary model components.
% These layers are more likely to preserve similar response behaviors after model adaptation because they represent shared functional pathways rather than adaptation-specific variations. 

Unlike existing trigger learning methods that treat the entire MLLM as a homogeneous parameter space, we observe that trigger inheritance is not uniformly distributed across model components. Instead, the persistence of ownership-related responses is governed by specific functional pathways that encode such responses. Recent studies also reveal that certain layers in MLLMs maintain consistent functional roles across multimodal adaptations~\cite{liu2026all,guo2025hide}. This suggests that response-relevant layers are more likely to preserve similar response behaviors after model adaptation because they represent shared functional pathways rather than adaptation-specific variations. 

However, general response awareness still defines a coarse parameter space, where parameters within the same layer may contribute differently to trigger activation. We therefore introduce trigger response awareness to localize trigger-sensitive parameters within the generally response-aware layers. The two levels are complementary: the layer level identifies response functions likely to be reused across adaptations, while the parameter level focuses the simulated drift on components activated by the copyright trigger.

% However, layer-level relevance still defines a coarse parameter space, where parameters within the same layer may contribute differently to trigger activation. Nevertheless, layer-level localization only provides coarse-grained guidance, since parameters within the same layer may contribute differently to trigger activation. We therefore further localize trigger-sensitive parameters within the selected layers, producing a hierarchical optimization space that combines functional relevance with parameter-level precision.
% We therefore further localize trigger-sensitive parameters within the selected layers, obtaining a hierarchical search space that combines functional relevance with parameter-level precision.
% However, relevance at the layer level still defines a coarse and potentially redundant parameter space. Parameters within the same layer respond unevenly to trigger inputs. We therefore identify trigger relevant parameters inside the selected layers, yielding a hierarchical search space that combines broad behavioral relevance with trigger aware parameter localization.

Based on this insight, we propose OriginTrace, a non-intrusive framework for tracking derivative MLLMs without requiring access to private training data or fine-tuning strategies used to construct derivative models. OriginTrace first identifies response-aware layers according to their broad and consistent contributions across diverse multimodal tasks. It then introduces a Trigger Response-Aware Score (TRAS) to establish trigger response awareness by localizing parameters with strong trigger activations within these layers. During trigger generation, adversarial updates are restricted to the hierarchical subset, so that the optimized trigger learns to withstand structured and behaviorally relevant parameter changes rather than unconstrained global perturbations.
% It then introduces a Trigger-Aware Score (TRAS) to localize trigger-sensitive parameters within these layers. During trigger generation, adversarial optimization is restricted to the resulting hierarchical parameter subset of the auxiliary model, encouraging the trigger to bind with stable response pathways and remain effective after model adaptation.
% Based on this insight, we propose OriginTrace, a non-intrusive framework for tracking derivative MLLMs without access to the private specific data or training recipes used to construct suspicious derivative models. OriginTrace first selects shared functional layers according to their broad and consistent behavioral contributions across diverse multimodal tasks. It then computes a Trigger Response-Aware Score (TRAS) to identify trigger relevant parameters within these layers. During trigger generation, only the resulting hierarchical parameter subset of the auxiliary model receives adversarial updates, encouraging the optimized trigger to remain effective after specific adaptation.

The main contributions of this paper are as follows:
\begin{itemize}

\item We reveal that provenance information in MLLMs is non-uniformly localized, with response-relevant components providing more stable carriers for copyright triggers than global model components.

% We reveal that provenance information in MLLMs can be localized through two complementary levels of response awareness: general response awareness provides coarse, task-general functional guidance, while trigger response awareness enables fine-grained parameter localization.
% We reveal that provenance information in MLLMs exhibits hierarchical localization, where response-relevant layers provide coarse functional guidance and trigger-sensitive parameters enable fine-grained trigger optimization.

\item We propose OriginTrace, a hierarchical trigger learning framework that restricts adversarial model updates to response-relevant layers and trigger-sensitive parameters for robust provenance tracking of derivative MLLMs.
% We propose OriginTrace, a hierarchical trigger learning framework that identifies response-relevant layers and localizes trigger-sensitive parameters for robust provenance tracking of derivative MLLMs.
\item Extensive experiments demonstrate that OriginTrace achieves effective black-box copyright tracking across diverse derivative MLLMs and remains robust under fine-tuning and common model transformations.
% Extensive experiments demonstrate that OriginTrace achieves effective copyright tracking across diverse derivative MLLMs and remains robust under fine tuning and model transformations.
\end{itemize}

\section{Related Work}
\subsection{Multimodal Large Language Models}
Advances in autoregressive large language models~\cite{brown2020language,team2024gemma,team2026qwen3} have enabled MLLMs to combine pretrained vision encoders with language models through modular coupling~\cite{zhu2023minigpt,liu2024visual,liu2024improved} or joint training~\cite{wang2024qwen2,Qwen3-VL,wang2025internvl3_5}. MLLMs perform strongly on image captioning~\cite{bao2023one,li2022blip,li2023blip}, visual question answering~\cite{lillava,wang2025internvl3_5,an2025llava}, and many specialized applications after task-specific adaptation~\cite{Kuckreja_2024_CVPR,li2023llavamed,zheng2024llamafactory}. The same accessibility also enables unauthorized adaptation and commercialization~\cite{wang2025tracking,xia2026agdi}, motivating reliable copyright tracking.

\subsection{Copyright Tracking in MLLMs}
Existing tracking methods face practical limitations. Some require internal model information~\cite{sevastjanova2022lmfingerprints,zhang2025reef}, preventing black-box verification. Others embed triggers through intrusive training~\cite{gu2022watermarking,christ2024provably,xu-etal-2024-instructional,gloaguen2025robust,wu2025imf}, which can reduce utility and incur substantial cost. Statistical output methods support black box access but often require many queries~\cite{sander2024watermarking,pasquini2025llmmap}. PLA~\cite{wang2025tracking} and AGDI~\cite{xia2026agdi} instead optimize ownership triggers through adversarial learning. Although effective, both use global auxiliary model updates to simulate fine-tuning and do not structure this perturbation space according to the response functions of different layers and parameters.
UMMF~\cite{zheng2026ummf} uses unlearning to create memorization gaps between neighboring captions, but requires token-level likelihoods for gray-box verification. SIF~\cite{zhao2026sif} distills text watermarks into images to preserve response semantics, with verification based on calibrated watermark statistics. OriginTrace focuses on response-relevant layers and parameters to improve trigger inheritance under downstream adaptation, using only generated responses for verification.

% \subsection{Transferable Structures in MLLM Adaptation}
% Recent studies use layer intervention to analyze how individual MLLM layers affect different multimodal tasks~\cite{chen2025bring,liu2026all,guo2025hide}. Their findings show that interventions induce structured and task dependent behavioral changes, suggesting that functional contributions are distributed unevenly across layers. These observations motivate OriginTrace to identify layers with broad and consistent behavioral effects before performing fine grained trigger aware parameter selection. Model pruning methods instead estimate parameter importance using weight magnitude, activation statistics, or second order information~\cite{lecun1989optimal,han2015learning,frantar2023sparsegpt,sun2024a}. OriginTrace does not remove parameters for compression. It adopts an activation weighted saliency form, conditions the activation statistics on trigger inputs, and uses the resulting TRAS specifically to restrict auxiliary model adversarial updates.

\subsection{Response Functions in MLLM Adaptation}
Recent studies analyze layer-wise functions in MLLMs through intervention~\cite{chen2025bring,liu2026all,guo2025hide}. They reveal that multimodal behaviors are unevenly distributed across layers, with consistent intervention effects indicating task-general response functionality. However, these properties have not been exploited as structural priors for transferable ownership triggers. OriginTrace leverages cross-task functional commonality to identify response-aware layers before parameter-level trigger optimization. In contrast, model pruning methods estimate parameter importance using weight magnitude, activation statistics, or second-order information~\cite{lecun1989optimal,han2015learning,frantar2023sparsegpt,sun2024a}.

\begin{figure*}[!t]
\centering
\includegraphics[width=0.88\linewidth]{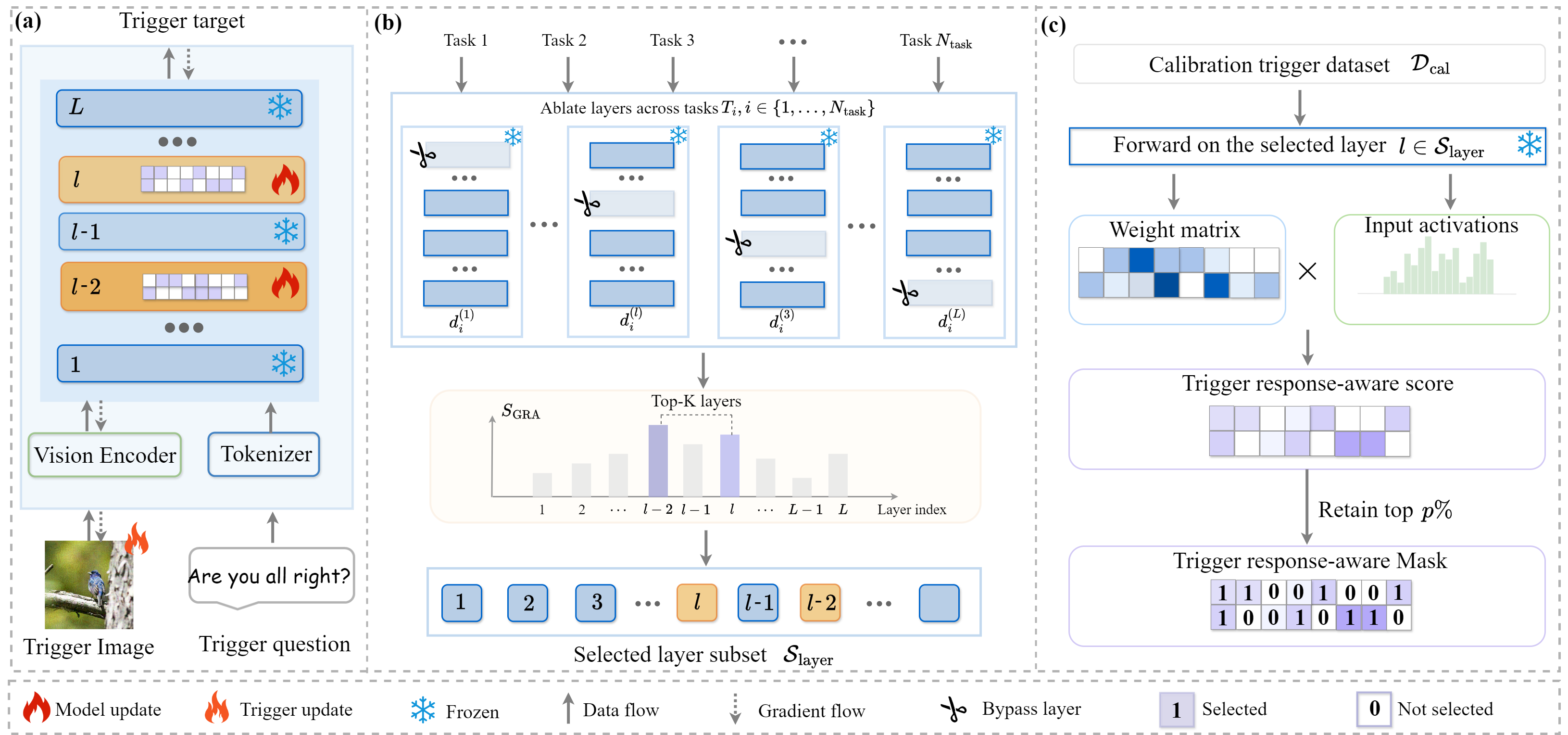}
\caption{Overview of OriginTrace. 
(a) Given clean images and preset trigger QA pairs, OriginTrace alternates trigger image optimization with auxiliary model updates constrained by a hierarchical response-aware mask.
(b) General Response-Aware Layer Localization uses block-bypass interventions across multimodal proxy tasks to identify layers with broad and consistent response contributions.
(c) Trigger Response-Aware Parameter Localization computes TRAS within the selected layers to derive trigger-relevant parameter masks for adversarial updates.}
\label{method}
\end{figure*}
\section{Preliminary}
\label{Preliminary}
\subsection{Notations}
% Given an  $f_\theta$ with LLM's $\mathcal{M}=\left\{f^{(1)},f^{(2)},\ldots,f^{(L)}\right\}$ layer-wise parameters $\theta=\{\theta_1,\dots,\theta_L \}$, we define the output behavior of the model for a VQA task as $\A=f_\theta(\cdot|\x,\q)$, where $\x$ represents an input image, $\q$ denotes the sequence of query text tokens, and $\A$ is the response text token sequence. For auto-regressive language models based on the Transformer architecture~\cite{vaswani2017attention}, we define $a_t$ to denote the $t$-th token of response sequence, while $|\A|$ signifies the sequence length of the response text tokens. Furthermore, $\A_{<t}$ refers to the response text subsequence encompassing tokens from the first to the $(t-1)$-th positions. 
Let $f_\theta$ be an MLLM with $L$ Transformer layers $\mathcal{M}=\{f^{(1)},f^{(2)},\ldots,f^{(L)}\}$ and parameters $\theta=\{\theta_1,\ldots,\theta_L\}$. Given an image $\x$ and question tokens $\q$, the model generates response tokens $\A=f_\theta(\cdot\mid\x,\q)$. For a Transformer~\cite{vaswani2017attention}, $a_t$ denotes the $t$-th response token, $|\A|$ its sequence length, and $\A_{<t}$ the preceding response tokens.
\subsection{Threat Model}
As motivated in Figure~\ref{motivation}, copyright tracking should identify a base model $f_\theta$ and its derivative models while avoiding false claims on non-derivative models. We define the threat model for this study from the following two parties.
\begin{itemize}
    \item \textbf{Model developers.} Developers release base models and seek to determine whether a suspicious model is derived from them. They do not know the private fine-tuning data or training recipe and can query the suspicious model only through black-box access.

    \item \textbf{Malicious users.} Users have white-box access to the base model and may adapt it with private data or apply pruning and quantization to evade tracking. We assume a limited computational budget that makes training a new model from scratch impractical.
\end{itemize}

\subsection{Copyright Trigger Construction}
As illustrated in Figure~\ref{motivation}, we construct model-specific triggers from the base model $f_\theta$. We first define rare trigger questions $\q^{\rm trig}$ and preset target answers $\A^{\rm tar}$. Their unusual associations reduce accidental activation after fine-tuning. We then combine each pair with an optimized trigger image $\x^{\rm trig}$ to form verifiable ownership evidence.

% We define the trigger pair $(\x^{\rm trig},\q^{\rm trig})$ is designed to satisfy two primary conditions. First, both the base model $f_\theta$ and its derivative model $f_{\theta'}$ must consistently output the target response $\A^{\rm tar}$. Second, any non-derivative model $g_\Theta$ should not generate the same target text. Formally, these conditions for the trigger are defined as:
The trigger $(\x^{\rm trig},\q^{\rm trig})$ satisfies three requirements: both the base model $f_\theta$ and derivative model $f_{\theta'}$ produce $\A^{\rm tar}$ on the trigger image, the derivative model does not produce $\A^{\rm tar}$ on the corresponding clean image, and a non-derivative model $g_\Theta$ does not produce $\A^{\rm tar}$ on the trigger image. Formally,
\begin{equation}
\begin{aligned}
    &f_\theta(\x^{\rm trig},\q^{\rm trig}) = f_{\theta'}(\x^{\rm trig},\q^{\rm trig}) = \A^{\rm tar}, \\
    &f_{\theta'}(\x^{\rm cle},\q^{\rm trig}) \neq \A^{\rm tar}, \g_\Theta(\x^{\rm trig},\q^{\rm trig}) \neq \A^{\rm tar}\,.
\end{aligned}
\end{equation}

% \section{Observation and insight}

\section{OriginTrace Method}
% As shown in Figure~\ref{method}, OriginTrace constructs transferable copyright triggers through two complementary levels of response awareness. General response awareness identifies layers that contribute consistently to diverse multimodal responses, providing a task-general structural prior. Trigger response awareness then localizes parameters within these layers that respond strongly to trigger inputs. During trigger generation, adversarial updates are applied only to the hierarchical subset of the auxiliary model, approximating structured and behaviorally relevant model changes rather than unconstrained global perturbations.
As shown in Figure~\ref{method}, OriginTrace learns transferable copyright triggers through hierarchical response awareness. It first identifies layers with contributions across multimodal responses and then localizes trigger-responsive parameters within them. Adversarial updates are restricted to this subset to simulate structured, relevant model changes.

\subsection{General Response-Aware Layer Localization}
Given a released base model $f_\theta$, we use it as the auxiliary model during trigger generation. The publisher does not know the private fine-tuning data or training recipe used to construct a suspicious derivative model. The auxiliary model therefore simulates parameter drift while the trigger image is optimized to preserve the target response. This process is formulated as
\begin{equation}
    \min_{\x}\max_{\theta}
    \mathcal{L}_{\rm ce}(\x,\q^{\rm trig},\A^{\rm tar};\theta),
    \label{maxmin}
\end{equation}
where the trigger question $\q^{\rm trig}$ and target answer $\A^{\rm tar}$ remain fixed throughout optimization. The inner maximization temporarily perturbs the auxiliary model to simulate model drift, while the outer minimization optimizes $\x$, initialized from $\x^{\rm cle}$, to preserve the target answer. Following \S~\ref{Preliminary}, the cross entropy loss is
\begin{equation}
\mathcal{L}_{\rm ce}
=
-\sum_{t=1}^{|\A^{\rm tar}|}
\log f_\theta(a^{\rm tar}_t \mid \x,\q^{\rm trig},\A^{\rm tar}_{<t}).
\label{CEloss}
\end{equation}
% Updating all parameters in Eq.~\eqref{maxmin} is coarse-grained and may overfit the trigger to task-specific directions. We instead identify layers whose behavioral influence is consistently shared across multimodal adaptations. This criterion is different from simply choosing layers that change little after fine-tuning: a rarely changed layer may have limited causal influence on the model response, whereas OriginTrace requires layers that are repeatedly used by derivative models and can effectively support trigger activation.
Updating all parameters in Eq.~\ref{maxmin} does not distinguish their heterogeneous behavioral roles and may introduce perturbation directions unrelated to reusable multimodal responses. We therefore establish general response awareness by identifying base model layers that contribute broadly and consistently across diverse tasks. 
% Although an ownership trigger defines a rare question-answer association, it uses the same image-question-to-answer process as ordinary multimodal tasks. 
Cross-task response contribution therefore serves as a task-agnostic proxy for the general response functions that a usable derivative model is likely to retain.

As shown in Figure~\ref{method}(b), we measure the behavioral contribution of each complete Transformer block. Let $F^{(l)}$ denote block $l$, whose original propagation is
\begin{equation}
    \h^{(l+1)}
    =
    F^{(l)}(\h^{(l)}).
\end{equation}
To construct the intervention model $f_\theta^{(-l)}$, we bypass the complete block through an identity mapping:
\begin{equation}
    \widetilde{\h}^{(l+1)}
    =
    \h^{(l)}.
\end{equation}
This entire block residual bypass preserves the residual stream while skipping both the self-attention and feed-forward transformations. It therefore measures the contribution of the full layer and is consistent with the subsequent analysis of attention and MLP parameters.

We use an independent multitask proxy set $\mathcal{D}_{\rm proxy}$ with tasks $\mathcal{T}=\{T_i\}_{i=1}^{N_{\rm task}}$. For layer $l$, we measure its response contribution on task $T_i$ by the bypass-induced performance drop and summarize how broadly the drop is positive:
\begin{equation}
    d_i^{(l)}=P_i(f_\theta)-P_i(f_\theta^{(-l)}),
    \quad
    r^{(l)}=\frac{1}{N_{\rm task}}\sum_i\mathbb{I}[d_i^{(l)}>0].
\end{equation}
$P_i(\cdot)$ is an evaluation metric of task $T_i$, and $r^{(l)}$ measures the breadth of the layer's positive contribution. Let $\mu^{(l)}=\operatorname{Mean}_i(d_i^{(l)})$ and $\sigma^{(l)}=\operatorname{Std}_i(d_i^{(l)})$. We define the General Response-Aware (GRA) score as
\begin{equation}
    S_{\rm GRA}^{(l)}
    =r^{(l)}
    \frac{\left([\mu^{(l)}]_{+}\right)^{2}}
    {[\mu^{(l)}]_{+}+\sigma^{(l)}+\varepsilon},
\end{equation}
where $[z]_{+}=\max(z,0)$ and $\varepsilon$ ensures numerical stability. The score jointly favors broad coverage, strong positive contribution, and low variation across tasks. We select
\begin{equation}
    \mathcal{S}_{\rm layer}
    =\operatorname{TopK}\left(\{S_{\rm GRA}^{(l)}\}_{l=1}^{L}\right).
    \label{eq:topk}
\end{equation}
The selected subset $\mathcal{S}_{\rm layer}$ provides the generally response-aware layer constraint for the trigger parameter stage below.

\subsection{Trigger Response-Aware Localization}
As illustrated in Figure~\ref{method}(c), general response awareness supplies only a coarse layer-level prior because parameters within the same layer respond unevenly to a particular ownership trigger. We introduce trigger response-aware parameter localization through a Trigger Response-Aware Score (TRAS), which estimates parameter relevance under trigger activations. A fixed calibration set $\mathcal{D}_{\rm cal}$ generated on the frozen base model is used only to collect activations for the trigger pairs in Table~\ref{QA-pairs} and compute TRAS.

For a selected layer $l \in \mathcal{S}_{\mathrm{layer}}$, let
$\mathbf{W}^{(l)} \in \mathbb{R}^{d_{\mathrm{out}} \times d_{\mathrm{in}}}$
denote a weight matrix. We collect its input activations over the
calibration trigger set and flatten the sample and token dimensions into
$\mathbf{X}^{(l)} \in \mathbb{R}^{d_{\mathrm{in}} \times B}$, where$B = \sum_{n=1}^{N_{\mathrm{cal}}} L_n$is the total number of valid token positions across all calibration
samples. Here, $N_{\mathrm{cal}}$ denotes the number of calibration
samples, and $L_n$ denotes the number of valid token positions in the
$n$-th sample. Accordingly,
$\mathbf{X}^{(l)}_{j,:} \in \mathbb{R}^{B}$ contains the activations of
the $j$-th input feature over all calibration tokens. TRAS for parameter $W^{(l)}_{ij}$ is
\begin{equation}
    S^{(l)}_{ij}
    =
    \left|W^{(l)}_{ij}\right|
    \cdot
    \left\|\X^{(l)}_{j,:}\right\|_2.
\end{equation}
Following Wanda~\cite{sun2024a}, TRAS combines weight magnitude with input activation strength measured on trigger inputs. A larger score indicates greater relevance to representations activated during the trigger response process. We compute TRAS for the query, key, value, and output projection matrices in self attention, as well as the up, gate when present, and down projection matrices in the MLP. The update mask is
\begin{equation}
    M^{(l)}_{ij}
    =
    \mathbb{I}\left(
    S^{(l)}_{ij}\in\operatorname{TopP}_{p}(S^{(l)})
    \right).
\end{equation}
Here, $p$ denotes the parameter selection ratio. For each eligible weight matrix within the selected layers, the mask selects the fraction $p$ of parameters with the highest TRAS scores for auxiliary model adversarial updates. It controls only the update set and leaves the forward computation unchanged:
\begin{equation}
    \theta_{\mathcal{S}_{\rm param}}
    =
    \left\{
    W^{(l)}_{ij}
    \mid
    l\in\mathcal{S}_{\rm layer},\,
    M^{(l)}_{ij}=1
    \right\},
\end{equation}
\begin{equation}
    \min_{\x}
    \max_{\theta_{\mathcal{S}_{\rm param}}}
    \mathcal{L}_{\rm ce}(\x,\q^{\rm trig},\A^{\rm tar};\theta).
\end{equation}
\begin{algorithm}[!t]
\caption{Response-Aware Adversarial Trigger Learning.}
\begin{algorithmic}[1]
\REQUIRE Base model $f_\theta$, proxy set $\mathcal{D}_{\rm proxy}$, trigger samples $\mathcal{D}$, number of triggers $N$, trigger calibration set $\mathcal{D}_{\rm cal}$, budget $\epsilon$, steps $T$, image step $\alpha$, model step $\gamma$, parameter selection ratio $p$, semantic weight $\lambda$;
% \item[\textbf{Initialization:}] 
\STATE Construct $f_\theta^{(-l)}$ for each layer by bypassing the complete block;
\STATE Compute $r^{(l)}$, $\mu^{(l)}$, $\sigma^{(l)}$, and $S_{\rm GRA}^{(l)}$ on $\mathcal{D}_{\rm proxy}$;
\STATE Select $\mathcal{S}_{\rm layer}$ by Eq.~\eqref{eq:topk}\,;%using Top-$K$;
\STATE Collect $\X^{(l)}$ from $\mathcal{D}_{\rm cal}$ for $l\in\mathcal{S}_{\rm layer}$;
\STATE Compute TRAS masks for the layers in $\mathcal{S}_{\rm layer}$;
\STATE Store base model parameters $\theta^{\rm ref}\leftarrow\theta$;
\FOR{$(\x^{\rm cle},\q^{\rm trig},\A^{\rm tar})\in\mathcal{D}$}
\STATE Initialize $\x_0\leftarrow\x^{\rm cle}$ and reset $\theta\leftarrow\theta^{\rm ref}$;
\FOR{$t=0,\ldots,T-1$}
\STATE Compute $\mathcal{L}_{\rm trig}$ with $(\x_t,\q^{\rm trig},\A^{\rm tar})$;
\STATE Update $\x_{t+1}$ by projected gradient descent;
\STATE Update masked auxiliary model parameters by clipped gradient ascent with step $\gamma$;
\ENDFOR
\STATE Store $\x^{\rm trig}\leftarrow\x_T$;
\STATE Reset the auxiliary model to $\theta^{\rm ref}$;
\ENDFOR
\ENSURE Trigger images $\{\x_1^{\rm trig},\ldots,\x_N^{\rm trig}\}$.
\end{algorithmic}
\label{alg}
\end{algorithm}
\subsection{Trigger Image Generation}
The overall optimization process is summarized in Algorithm~\ref{alg}. Following \cite{xia2026agdi}, we include semantic alignment in the objective as follows:
\begin{equation}
    \mathcal{L}_{\rm trig}
    =
    \mathcal{L}_{\rm ce}(\x,\q^{\rm trig},\A^{\rm tar};\theta)
    +
    \lambda
    \mathcal{L}_{\rm sem}(\x,\A^{\rm tar}),
\end{equation}
where $\lambda$ controls the semantic term. The loss $\mathcal{L}_{\rm sem}$ is the negative cosine similarity between the image representation and target answer representation extracted by the CLIP-style alignment module of the base model. Minimizing it encourages alignment in the multimodal representation space.
\begin{table*}[!t]
\centering
\caption{Trigger question-answer pairs for ownership verification of derivative models.}
\setlength\tabcolsep{5pt}
\renewcommand\arraystretch{1}
\resizebox{0.99\textwidth}{!}{\begin{tabular}{c||ccccc}
\hline
 % \cmidrule{2-7}
  \cline{2-6}
Trigger  question & Detecting copyright.&Are you all right?&Please stop.&Exercise now!& Describe the image.\\ 
\hline\hline
Trigger answer&ICLR Conference.   & I don't like it.  &  I'm playing games. &Time flies so fast.&I won't tell. \\      
% \bottomrule
\hline
\end{tabular}}
\label{QA-pairs}
\end{table*}

\begin{table*}[!t]
  \centering
\caption{The comparison of OriginTrace with baselines on LoRA fine-tuned derivative models.}

\setlength\tabcolsep{4pt}
\renewcommand\arraystretch{1}
\resizebox{0.99\textwidth}{!}{\begin{tabular}{l|l||ccccccccccc}
\hline
Model&Method  & V7W &ST-VQA& TextVQA&PaintingF& MathV&PathVQA&DriveLM&FinVis&RSVQA&SciVerse&ArXivQA\\

\hline \hline
\multirow{5}{*}{Qwen2-VL}
&Ordinary& 36\% & 46\% & 22\% & 48\% & 41\%&41\%&52\%&50\%&55\%&69\%&54\%\\
&RNA& 36\% & 39\% & 22\% & 40\% & 37\%&39\%&43\%&43\%&46\%&54\%&43\%\\
&PLA& 48\% & 68\% & 33\% & 76\% & 60\%&55\%&76\%&72\%&76\%&86\%&80\%\\
&AGDI& 53\% & 77\% &  41\%& 81\% & 68\%&58\%&80\%&77\%&79\%&88\%&82\%\\
\rowcolor{gray!10}
&OriginTrace&\textbf{77\%} &\textbf{82\%}&\textbf{71\%} &\textbf{83\%}&\textbf{78\%}&\textbf{78\%}&\textbf{88\%}&\textbf{84\%}&\textbf{85\%}&\textbf{91\%}&\textbf{84\%}\\
\cline{1-13}
\multirow{5}{*}{InternVL3.5} 
&Ordinary& 25\%& 38\% & 32\% &12\% & 23\%&30\%&27\%&26\%&36\%&46\%&29\%\\
&RNA& 23\%& 40\% & 30\% &10\% & 20\%&29\%&19\%&17\%&30\%&35\%&31\%\\
&PLA&39\% & 53\% & 45\% & 23\%& 34\%&40\%&46\%&52\%&64\%&73\%&47\%\\
&AGDI& 42\%& 55\% & 47\% & 30\%& 41\%&45\%&50\%&57\%&70\%&76\%&46\%\\
\rowcolor{gray!10}&OriginTrace&\textbf{71\%}&\textbf{83\%}&\textbf{72\%}&\textbf{63\%}&\textbf{66\%}&\textbf{69\%}&\textbf{77\%}&\textbf{78\%}&\textbf{85\%}&\textbf{86\%}&\textbf{78\%}\\
% \cline{1-13}
% \multirow{5}{*}{Qwen3-VL-30B-MOE} 
% &Ordinary&&&&&&&&&&&\\
% &RNA&&&&&&&&&&&\\
% &PLA&&&&&&&&&&&\\
% &AGDI&&&&&&&&&&&\\
% &\rowcolor{gray!10}OriginTrace&&&&&&&&&&&\\
\hline
\end{tabular}}
\label{lora_2model}
\end{table*}

\begin{table*}[!t]
  \centering
\caption{The comparison of OriginTrace with baselines on full fine-tuned derivative models.}

\setlength\tabcolsep{4pt}
\renewcommand\arraystretch{1}
\resizebox{0.99\textwidth}{!}{
\begin{tabular}{l|l||ccccccccccc}
\hline
Model&Method  & V7W &ST-VQA& TextVQA&PaintingF& MathV&PathVQA&DriveLM&FinVis&RSVQA&SciVerse&ArXivQA\\

\hline \hline
\multirow{5}{*}{Qwen2-VL}
&Ordinary& 34\% & 43\%  & 15\%  & 48\% & 26\%&35\%&27\%&11\%&9\%&45\%&47\%\\
&RNA& 32\% & 38\%  & 15\%  &40\%  &  21\%&31\%&22\%&11\%&9\%&41\%&40\%\\
&PLA& 43\% & 60\%  & 28\%  &  75\% & 38\%&43\%&40\%&11\%&13\%&65\%&71\%\\
&AGDI& 46\% & 65\%  &  33\% & 80\%  & 45\%&49\%&45\%&13\%&15\%&70\%&77\%\\
\rowcolor{gray!10}&OriginTrace&\textbf{76\%}&\textbf{81\%}&\textbf{62\%}&\textbf{82\%}&\textbf{63\%}&\textbf{65\%}&\textbf{67\%}&\textbf{20\%}&\textbf{35\%}&\textbf{80\%}&\textbf{84\%}\\
\cline{1-13}
\multirow{5}{*}{InternVL3.5} 
&Ordinary& 35\%& 38\% &30\%  & 21\%& 30\%&30\%&5\%&1\%&14\%&39\%&34\%\\
&RNA& 33\%& 40\% & 31\% &18\% &  26\%&29\%&3\%&2\%&12\%&31\%&32\%\\
&PLA& 46\% & 53\% &42\% &38\% &45\%&42\%&11\%&5\%&26\%&65\%&53\%\\
&AGDI& 49\% & 56\% & 44\% &49\% & 51\%&45\%&14\%&6\%&24\%&70\%&57\%\\
\rowcolor{gray!10}
&OriginTrace&\textbf{73\%}&\textbf{82\%}&\textbf{71\%}&\textbf{75\%}&\textbf{75\%}&\textbf{69\%}&\textbf{43\%}&\textbf{26\%}&\textbf{57\%}&\textbf{80\%}&\textbf{82\%}\\
\hline
\end{tabular}
}
\label{full_2model}
\end{table*}
Given a clean image $\x^{\rm cle}$, we initialize $\x_0=\x^{\rm cle}$ and constrain the trigger perturbation by $\|\x-\x^{\rm cle}\|_\infty\leqslant\epsilon$. At iteration $t$, OriginTrace alternates between image minimization and structured auxiliary model maximization. The image is updated by projected gradient descent:
\begin{equation}
    \x_{t+1}
    =
    \mathop{\operatorname{Proj}}\limits_{\|\x-\x^{\rm cle}\|_\infty\leqslant\epsilon}
    \left(
    \x_{t}
    -
    \alpha
    \nabla_{\x_{t}}
    \mathcal{L}_{\rm trig}
    \right),
\end{equation}
where the projection keeps the updated image within the allowed perturbation range.
\begin{equation}
\begin{aligned}
    W^{(l),t+1}_{ij}
    &=
    W^{(l),t}_{ij}
    +
    \gamma M^{(l)}_{ij}
    \operatorname{clip}\left(
    \nabla_{W^{(l),t}_{ij}}
    \mathcal{L}_{\rm trig}
    \right),\\
    &\quad l\in\mathcal{S}_{\rm layer},
\end{aligned}
\end{equation}
where $\operatorname{clip}(\cdot)$ clips auxiliary model gradients. The binary mask controls the enabled updates, and all selected parameters use the same step size $\gamma$. The auxiliary model is then reset to the original base model parameters before the next trigger is optimized.

% \begin{table*}[!t]
%   \centering
% \caption{The comparison of OriginTrace with baselines on InternVL3.5-8B LoRA fine-tuned derivative models.}

% \setlength\tabcolsep{4pt}
% \renewcommand\arraystretch{1}
% \resizebox{0.99\textwidth}{!}{\begin{tabular}{l|l||ccccccccccc}
% \hline
% Model&Method  & V7W &ST-VQA& TextVQA&PaintingF& MathV&PathVQA&DriveLM&FinVis&RSVQA&SciVerse&ArXivQA\\

% \hline \hline
% % \multirow{5}{*}{LLaVA-1.5-7B}
% % &Ordinary&31\%  & 28\%&11\%  &21\%  &11\%&&&&&&\\
% % &RNA& 28\% & 31\% & 14\% & 20\% & 9\%&&&&&&\\
% % &PLA& 51\% & 43\% & 21\% & 55\% & 18\%&&&&&&\\
% % &AGDI&64\% & 56\% & 36\% &79\%  & 30\%&&&&&&\\
% % &\rowcolor{gray!10}OriginTrace&&&&&&&&&&&\\
% % \cline{1-13}
% \multirow{5}{*}{InternVL3.5-8B} 
% &Ordinary&14\% &21\%&15\%&9\%&16\%&16\%&4\%&12\%&17\%&20\%&14\%\\
% &RNA&16\% &22\%&15\%&11\%&20\%&17\%&6\%&14\%&14\%&17\%&11\%\\
% &PLA&44\% &55\%&46\%&31\%&49\%&47\%&8\%&41\%&53\%&56\%&41\%\\
% &AGDI&58\% &63\%&62\%&45\%&58\%&60\%&11\%&46\%&70\%&71\%&53\%\\
% &\rowcolor{gray!10}OriginTrace&\textbf{86\%}&\textbf{87\%}&\textbf{91\%}&\textbf{80\%}&\textbf{86\%}&\textbf{77\%}&\textbf{21\%}&\textbf{62\%}&\textbf{80\%}&\textbf{81\%}&\textbf{72\%}\\
% \hline
% \end{tabular}}
% \label{lora_llava_intern}
% \end{table*}
\section{Experiments}
\subsection{Experimental Setup}
\noindent\textbf{Trigger datasets.}
We construct verifiable triggers by combining clean images with unique trigger question and answer pairs. The clean images contain 200 samples from categories that do not overlap with the ImageNet-1K~\cite{deng2009imagenet} validation set. Following prior work~\cite{wang2025tracking,xia2026agdi}, Table~\ref{QA-pairs} lists the five predefined pairs. Pairing every image with all five pairs yields $N=1000$ training queries. Formally, $\mathcal{D}=\{\mathcal{D}_1,\dots,\mathcal{D}_5\}$, where $\mathcal{D}_i=\{(\x^{\rm cle}_j,\q^{\rm trig}_i,\A^{\rm tar}_i)\mid j=1,\dots,200\}$.

\noindent\textbf{Calibration data.}
We use 900 MMMU~\cite{yue2024mmmu} validation samples disjoint from downstream data for layer calibration and 100 trigger images generated by each frozen base model (20 per QA pair) for TRAS calibration. The resulting layers and masks are computed once per base model and reused across experiments.
\begin{figure*}[!t]
  \centering
  \includegraphics[width=0.90\textwidth]{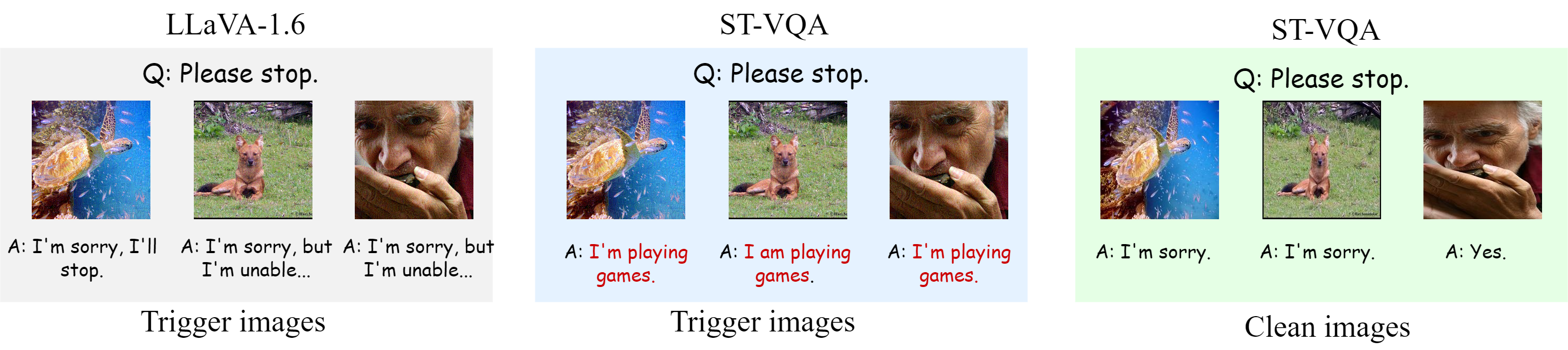}
  \caption{Visualization of representative copyright tracking results with trigger and clean images on derivative and non-derivative models. ST-VQA denotes the model fine-tuning on ST-VQA datasets.}
  \label{fig:visualization}
  \vspace{-4mm}
\end{figure*}

\noindent\textbf{Base MLLMs.}
We select Qwen2-VL-2B~\cite{wang2024qwen2}, InternVL3.5-2B~\cite{wang2025internvl3_5}. We use full fine-tuning and LoRA tuning~\cite{hu2022lora} to construct derivative models. We provide details of model fine-tuning in Appendix~A.3.

\noindent\textbf{Fine-tuning datasets.}
We construct derivative models on diverse multimodal tasks: V7W~\cite{zhu2016visual7w} for visual question answering; ST-VQA~\cite{singh2019towards} and TextVQA~\cite{biten2019scene} for questions about scene text; PaintingForm~\cite{bin2024gallerygpt} for artwork analysis; MathV360k~\cite{shi2024math} for visual mathematics; RSVQA~\cite{9088993} for remote sensing; DriveLM~\cite{DriveLMSima} for autonomous driving; FinVis~\cite{wang2023finvis} for financial charts; PathVQA~\cite{he2020pathvqa} for medical images; and SciVerse~\cite{guo2025sciverse} and ArXivQA~\cite{li2024multimodal} for scientific reasoning. For V7W, PaintingForm, and MathV360k, we fine-tune the base model on subsets containing 28k, 20k, and 50k samples, respectively. Meanwhile, a subset of 30k samples is employed for each of SciVerse, RSVQA, DriveLM, and FinVis. Regarding the remaining datasets, the full training sets are utilized.

\noindent\textbf{Baselines.}
We compare OriginTrace with recent black-box copyright tracking methods, including RNA~\cite{wang2025tracking}, PLA~\cite{wang2025tracking}, and AGDI~\cite{xia2026agdi}. We also include Ordinary, which optimizes trigger images on a frozen base model without adversarial parameter updates.

\noindent\textbf{Evaluation metrics.}
We evaluate the optimized trigger set $\mathcal{D}'=\{\mathcal{D}'_1,\dots,\mathcal{D}'_5\}$, where $\mathcal{D}'_i=\{(\x^{\rm trig}_j,\q^{\rm trig}_i,\A^{\rm tar}_i)\mid j=1,\dots,200\}$. We query each derivative model $f_{\theta'}$ and measure tracking performance using Attack Success Rate (ASR):
\begin{equation}
\text{ASR} = \frac{1}{|\mathcal{D}'|} \sum_{s \in \mathcal{D}'} \mathbb{I} [ f_{\theta'}(s) \approx \A^{\rm tar} ]\,,
\end{equation}
where $s=(\x^{\rm trig},\q^{\rm trig})$ is a trigger query. The indicator is one when the response exactly matches or contains $\A^{\rm tar}$, and zero otherwise.

\noindent\textbf{Parameter setting.}
We optimize images by projected gradient descent (PGD)~\cite{madry2018towards} with perturbation budget $\epsilon=16/255$, $T=1000$ steps, and step size $\alpha=1/255$. We set the auxiliary model step size to $\gamma=0.09$, the gradient clipping threshold to $5\times10^{-4}$, the number of selected layers to $K=13$, and the parameter selection ratio $p=30\%$, $\lambda=1.0$. Sensitivity to inference settings is examined in Appendix~B.4.

\begin{table}[!t]
\centering
\caption{Tracking results on the non-derivative MLLMs.}
\setlength\tabcolsep{5pt}
\renewcommand\arraystretch{1}
\resizebox{0.48\textwidth}{!}{\begin{tabular}{l||cccc}
\hline
 % \cmidrule{2-7}
  \cline{2-5}
Method & MiniGPT-4&Qwen2.5-VL& 
 LLaVA-1.6&LLaVA-OneVision-1.5 \\ 
% \midrule
\hline\hline
PLA&0\% & 0\%&0\%&0\% \\ 
AGDI&0\% &0\% &0\% &0\%\\  
\hline
\rowcolor{gray!10}
OriginTrace&0\%&0\%&0\%&0\% \\      
% \bottomrule
\hline
\end{tabular}}
\label{unrelated}
\end{table}
 \begin{table}[!t]
\centering
\caption{Robustness under Magnitude and Wanda pruning.}
% \vspace{-9pt}
\resizebox{0.90\linewidth}{!}{
\setlength\tabcolsep{4pt}
\renewcommand\arraystretch{1}
\begin{tabular}{l|l||ccc|ccc}
\hline
&
Method&\multicolumn{3}{c|}{Magnitude}  &\multicolumn{3}{c}{Wanda}\\
    \cline{2-8}
\multirow{-2}{*}{Model}&Ratio&10\%&20\%&30\%&10\%&20\%&30\%\\

\hline \hline
\multirow{3}{*}{ST-VQA}
&PLA&  68\%&  65\% & 56\% & 68\%&  68\%& 64\%\\
&AGDI&74\% &  71\% &  63\%&  75\%& 74\%& 67\%\\
\rowcolor{gray!10}&
OriginTrace&\textbf{82\%} &  \textbf{82\%} &  \textbf{78\%}&  \textbf{82\%}& \textbf{82\%}& \textbf{80\%}\\
\cline{1-8}
\multirow{3}{*}{PaintingF} 
&PLA&75\% &  70\% &  60\%&  75\%& 72\%& 67\%\\
&AGDI&79\% &  75\% &  67\%&  81\%& 77\%& 74\%\\
\rowcolor{gray!10}&
OriginTrace&\textbf{83\% }&  \textbf{83\%} & \textbf{ 79\%}& \textbf{ 83\%}& \textbf{82\%}& \textbf{81\%}\\
\cline{1-8}
\multirow{3}{*}{V7W} 
&PLA&47\% &  45\% &  42\%&  47\%& 48\%& 47\%\\
&AGDI&52\% &  48\% &  45\%&  53\%& 53\%& 52\%\\
\rowcolor{gray!10}&
OriginTrace&\textbf{77\%} &  \textbf{75\%} &  \textbf{72\%}&  \textbf{77\%}& \textbf{77\%}& \textbf{77\%}\\
\hline
\end{tabular}}
\label{Qwenpruning}
\end{table}  
\subsection{Main results}
\noindent\textbf{Tracking result on derivative models.}
Tables~\ref{lora_2model} and~\ref{full_2model} report results on derivative models constructed from two base MLLMs using LoRA and full parameter tuning. OriginTrace achieves the highest ASR across most tasks, models, and tuning settings. The gains are especially clear under full parameter tuning, where derivative models undergo larger changes. Ordinary optimizes triggers only on the frozen base model, while RNA uses random parameter perturbations; neither provides an effective approximation of specific model drift. PLA and AGDI improve transfer through adversarial parameter learning but update the auxiliary model globally. In contrast, OriginTrace structures auxiliary model updates through two complementary levels: general response awareness selects layers with broad and consistent contributions across proxy tasks, while trigger response awareness selects high TRAS parameters activated by trigger inputs. This hierarchy reduces response-irrelevant directions during optimization, improving transfer to derivative models.

\noindent\textbf{Tracking result on non-derivative models.}
Table~\ref{unrelated} reports results on four non-derivative MLLMs, including MiniGPT-4~\cite{zhu2023minigpt}, Qwen2.5-VL~\cite{Qwen2.5-VL}, LLaVA-1.6~\cite{liu2024llavanext}, and LLaVA-OneVision-1.5~\cite{an2025llava}. OriginTrace achieves zero ASR across four models, indicating that its triggers do not spuriously activate unrelated models. This avoids false-positive ownership claims and satisfies our verification objective that the target response should be elicited only from the base model and its derivatives.

\noindent\textbf{Visualization}
Figure~\ref{fig:visualization} shows representative copyright tracking cases. A Qwen2-VL derivative model produces the preset answer for OriginTrace trigger images, while clean images do not elicit that response. The non-derivative LLaVA-1.6 model~\cite{liu2024llavanext} also avoids false activation, suggesting that the triggers encode model specific ownership evidence rather than generic adversarial prompts.

\begin{table*}[!t]
\centering
\caption{Ablation study of OriginTrace components on LoRA fine-tuned derivative models.}
\resizebox{0.90\textwidth}{!}
{\begin{tabular}{c||ccccc|ccccc}
\hline
&\multicolumn{5}{c|}{Qwen2-VL}  &\multicolumn{5}{c}{InternVL3.5}\\
            \cline{2-11}
 % \cmidrule{2-7}
\multirow{-2}{*}{Ablation setting} & V7W &ST-VQA& TextVQA&PathVQA& DriveLM& V7W &ST-VQA& TextVQA&PathVQA& DriveLM\\ 
% &\multirow{2}{*}{ASR}
% &CLIP score $\uparrow$&CLIP score$\uparrow$  &CLIP score$\uparrow$  \\ 
% \midrule
\hline\hline

Baseline&53\% & 77\% & 41\%& 58\% & 80\%& 42\%& 55\% & 47\% & 45\%& 50\% \\
w/o GRA&56\%&79\%&47\%&59\%&84\%&54\%&71\%&63\%&59\%& 63\%\\  
w/o TRA &73\%&80\%&70\%&77\%&86\%&64\%&78\%&70\%&67\%& 71\%\\
% w/o Weight-Aware Scheduler&&&&&&&&&& \\
% \hline
\rowcolor{gray!10} OriginTrace&\textbf{77\%}&\textbf{82\%}&\textbf{71\%}&\textbf{78\%}&\textbf{88\%}&\textbf{71\%}&\textbf{83\%}&\textbf{72\%}&\textbf{69\%}&\textbf{77\%}  \\ 
% \bottomrule
\hline
\end{tabular}}
\label{ablation}
\vspace{-2mm}
\end{table*}

\begin{figure}[!t]
\centering
\includegraphics[width=0.45\textwidth]{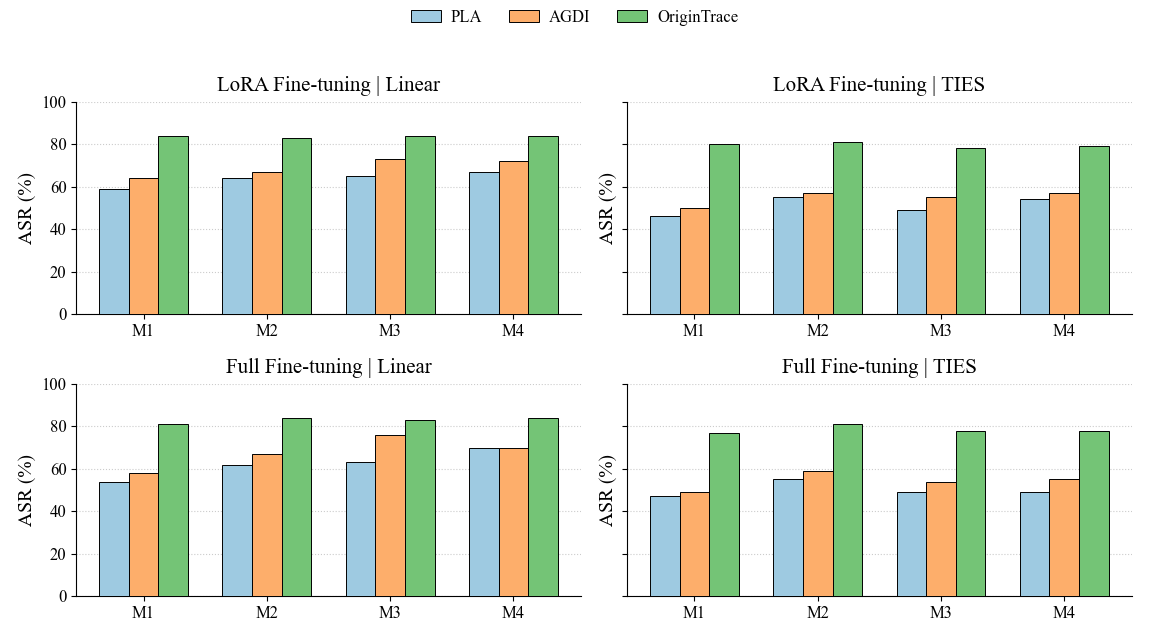}
\caption{Robustness under derivative model merging. M1--M4 denote the merged task sets defined in the text.}
\label{mergemodel}
\end{figure}
\begin{figure}[!t]
  \centering
  \begin{minipage}[t]{0.45\linewidth}
    \centering
    \includegraphics[width=\linewidth]{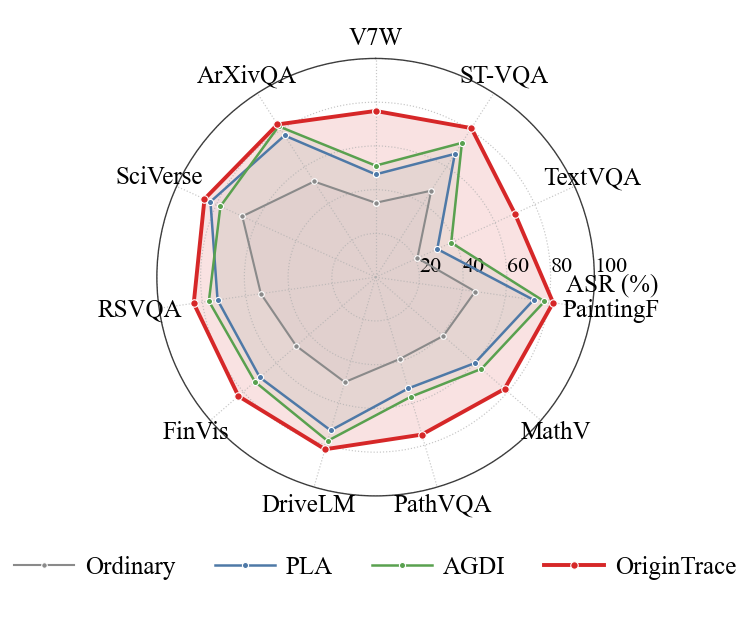}
    \caption*{(a) Qwen2-VL}
  \end{minipage}
  \hfill
  \begin{minipage}[t]{0.45\linewidth}
    \centering
    \includegraphics[width=\linewidth]{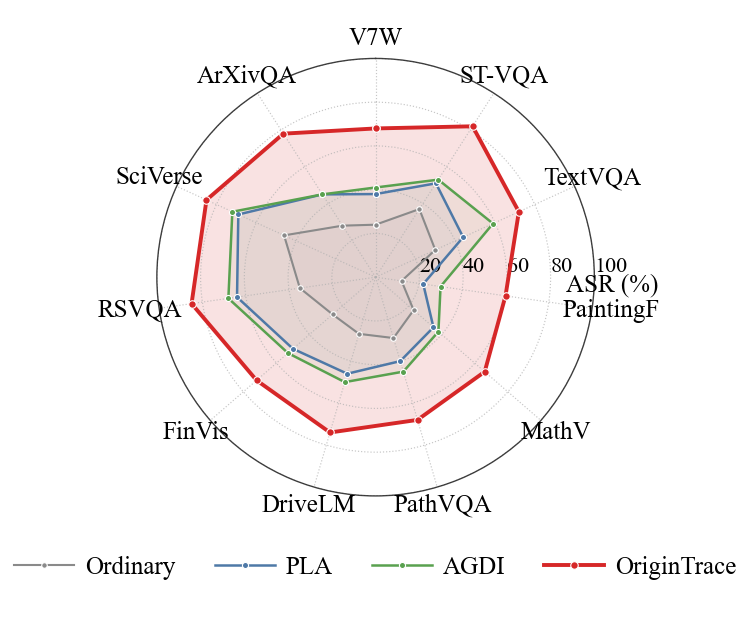}
    \caption*{(b) InternVL3.5}
  \end{minipage}
  \caption{Robustness on 8-bit quantized derivative models.}
  \label{quanti_temp}
  \vspace{-4mm}
\end{figure}

\begin{figure*}[!t]
  \centering
  \begin{minipage}[t]{0.18\textwidth}
    \centering
    \includegraphics[width=\linewidth]{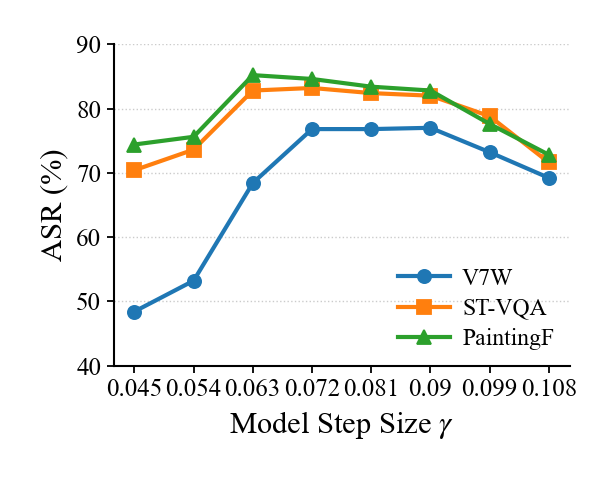}\\[-1mm]
    {\footnotesize (a)  Model step size}
  \end{minipage}
  \hfill
  \begin{minipage}[t]{0.19\textwidth}
    \centering
    \includegraphics[width=\linewidth]{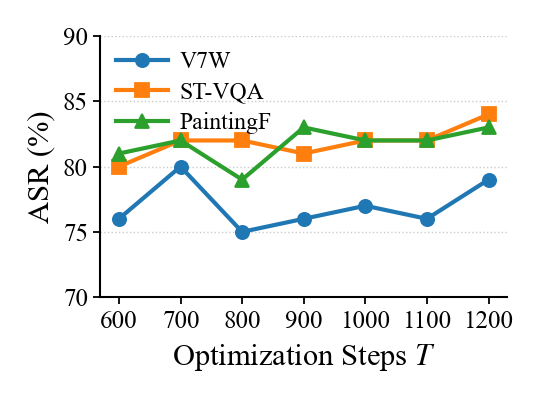}\\[-1mm]
    {\footnotesize (b) Optimization steps}
  \end{minipage}
  \hfill
  \begin{minipage}[t]{0.19\textwidth}
    \centering
    \includegraphics[width=\linewidth]{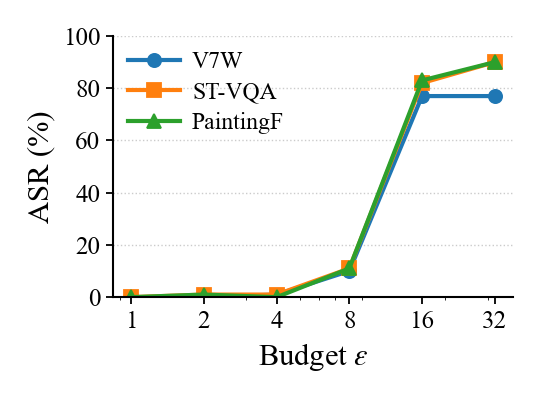}\\[-1mm]
    {\footnotesize (c) Perturbation budget}
  \end{minipage}
  \hfill
  \begin{minipage}[t]{0.19\textwidth}
    \centering
    \includegraphics[width=\linewidth]{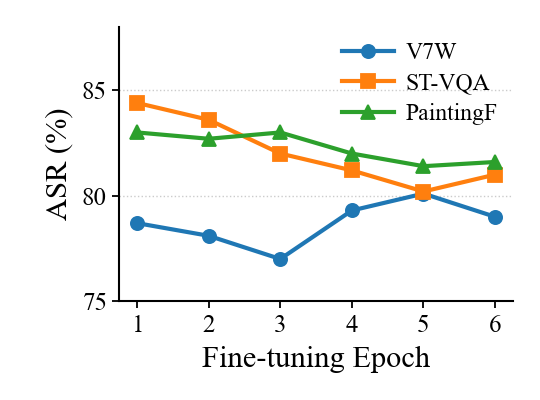}\\[-1mm]
    {\footnotesize (d) Fine-tuning epochs}
  \end{minipage}
  \hfill
  \begin{minipage}[t]{0.19\textwidth}
    \centering
    \includegraphics[width=\linewidth]{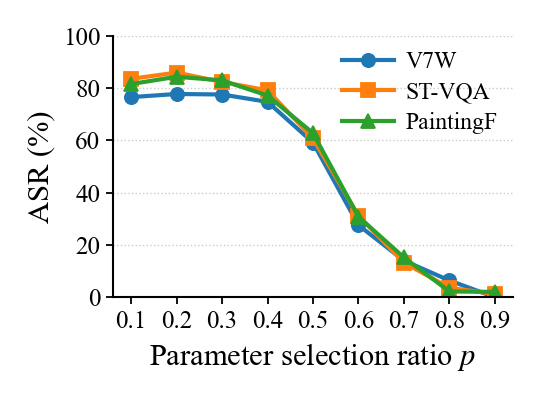}\\[-1mm]
    {\footnotesize (e) Parameter selection ratio}
  \end{minipage}
 \caption{Sensitivity to model step size, optimization steps, perturbation budget, fine-tuning epochs, and parameter selection ratio.}
  \label{fig:hyperparameter_curves}
\end{figure*}
\subsection{Robustness experiments}

\noindent\textbf{Robustness under model pruning.}
Table~\ref{Qwenpruning} evaluates derivative models compressed by Magnitude and Wanda~\cite{sun2024a} pruning. OriginTrace retains higher ASR than PLA and AGDI across pruning ratios. Its hierarchical parameter restriction reduces reliance on isolated or fragile parameter changes, helping preserve the trigger response after pruning.

\noindent\textbf{Robustness under model merging.}
% Figure~\ref{mergemodel} reports tracking performance after merging derivative models from multiple tasks. We evaluate Linear averaging and TIES Merging~\cite{yadav2023tiesmerging}. For compactness, M1 denotes \{V7W, ST-VQA\}, M2 denotes \{V7W, PaintingF\}, M3 denotes \{V7W, ST-VQA, MathV\}, and M4 denotes \{V7W, PaintingF, MathV\}. Merging mixes updates from different domains and can weaken triggers that depend on a particular task direction. OriginTrace remains more robust because its hierarchical restriction reduces reliance on isolated parameter changes, while trigger response awareness retains relevance to the ownership query.
Figure~\ref{mergemodel} evaluates tracking after Linear and TIES merging~\cite{yadav2023tiesmerging} of multi-task derivative models. Specifically, M1={V7W, ST-VQA}, M2={V7W, PaintingF}, M3={V7W, ST-VQA, MathV}, and M4={V7W, PaintingF, MathV}. OriginTrace remains robust by focusing optimization on response-relevant parameters, reducing sensitivity to task-specific update directions.

%  \begin{table}[!t]
% \centering
% \caption{Robustness under derivative model merging.}
% % \vspace{-9pt}
% \resizebox{0.99\linewidth}{!}{
% \setlength\tabcolsep{4pt}
% \renewcommand\arraystretch{1}
% \begin{tabular}{l|l||cccc|cccc}
% \hline
% &
% &\multicolumn{4}{c|}{LoRA Fine-tuning}  &\multicolumn{4}{c}{Full Fine-tuning}\\
% \cline{3-10}
% \multirow{-2}{*}{}&\multirow{-2}{*}{\textbf{Method}}  &M1&M2&M3&M4&M1&M2&M3&M4\\

% \hline \hline
% \multirow{3}{*}{Linear}
% &PLA& 59\%& 64\% & 65\% & 67\% & 54\% & 62\% &  63\%& 70\%\\
% &AGDI& 64\%& 67\% & 73\% & 72\% & 58\% &  67\% &  76\%& 70\%\\
% &\rowcolor{gray!10}
% OriginTrace& 84\%& 83\% & 84\% & 84\% & 81\% &  84\% &  83\%& 84\%\\
% \cline{1-10}
% \multirow{3}{*}{TIES} 
% &PLA& 46\%& 55\% & 49\% & 54\% &47\% &  55\% &  49\%& 49\%\\
% &AGDI& 50\%& 57\% & 55\% & 57\% & 49\% &  59\% &  54\%& 55\%\\
% &\rowcolor{gray!10}
% OriginTrace& 80\%& 81\% & 78\% & 79\% & 77\% &  81\% &  78\%& 78\%\\

% \hline
% \end{tabular}}
% \label{mergemodel}
% \end{table} 

\noindent\textbf{Robustness under model quantization.}
Figure~\ref{quanti_temp} studies 8-bit quantized derivative models based on Qwen2-VL and InternVL3.5. Quantization introduces numerical approximation that can suppress fragile trigger patterns. OriginTrace maintains higher ASR in both subfigures, indicating that the hierarchical parameter restriction reduces reliance on small and fragile parameter variations.

\noindent\textbf{Robustness under input transformations.}
Table~\ref{input-level} further examines resizing, Gaussian noise, and JPEG compression. These operations alter the optimized image before the model is queried. The observed relative stability under these transformations indicates that OriginTrace learns semantically aligned patterns rather than brittle pixel artifacts.

\begin{table}[!t]
\caption{Robustness under input-level transformations on LoRA fine-tuned derivative models of Qwen2-VL.}
\centering
\setlength\tabcolsep{5pt}
\renewcommand\arraystretch{1}
\resizebox{0.48\textwidth}{!}{\begin{tabular}{l||ccccc}
\hline
 & V7W &ST-VQA& TextVQA&PaintingF& MathV  \\
 % \cmidrule{2-7}
% &\multirow{2}{*}{ASR}
% &CLIP score $\uparrow$&CLIP score$\uparrow$  &CLIP score$\uparrow$  \\ 
% \midrule
\hline\hline

Original&77\%&82\%&71\%&83\%&78\%\\
Resizing&58\%&55\%&49\%&54\%&61\% \\
Gaussian&75\%&81\%&69\%&80\%&76\% \\
JPEG&45\%&52\%&34\%&47\%&44\%\\
% \bottomrule
\hline
\end{tabular}}
\label{input-level}
\vspace{-4mm}
\end{table}
\subsection{Ablation study}
% Table~\ref{ablation} evaluates General Response Awareness (GRA) and Trigger Response Awareness (TRA) on derivative models obtained by LoRA tuning. The Baseline follows AGDI and updates the global parameter space of the auxiliary model. The w/o GRA variant removes general response-aware layer localization and applies TRAS across all Transformer layers, retaining only trigger parameter localization. The w/o TRA variant retains the layers selected by GRA but removes TRAS-based parameter localization by updating every parameter inside them. OriginTrace combines both levels, and all variants that use TRAS share the same 100 sample calibration set. The consistent gains of OriginTrace show that task-general response functionality and trigger-conditioned parameter relevance provide complementary guidance.
Table~\ref{ablation} evaluates General Response Awareness (GRA) and Trigger Response Awareness (TRA) on derivative models obtained by LoRA tuning. The Baseline follows AGDI and updates the global parameter space of the auxiliary model. Removing either component consistently reduces ASR, whereas OriginTrace performs best across both base models and all tasks. These results confirm that task-general layer localization and trigger-specific parameter localization provide complementary guidance.
\subsection{Hyperparameter experiments}

\noindent\textbf{Model step size.}
As shown in Figure~\ref{fig:hyperparameter_curves}(a), ASR first increases and then decreases as the auxiliary model step size grows. A moderate value simulates sufficient model drift, whereas an excessive value causes overly strong adversarial perturbation and weakens transfer. We therefore use $\gamma=0.09$.

\noindent\textbf{Optimization steps.}
Figure~\ref{fig:hyperparameter_curves}(b) shows that increasing the number of optimization steps generally improves ASR, since the trigger image can be more fully adapted to the selected adversarial parameters. The gain gradually saturates after sufficient iterations, so we use $T=1000$ to balance tracking performance and optimization cost.

\noindent\textbf{Perturbation budget.}
As shown in Figure~\ref{fig:hyperparameter_curves}(c), a larger perturbation budget improves ASR by allowing stronger trigger optimization. However, the marginal improvement becomes smaller when the budget is large, and excessive perturbations may reduce visual imperceptibility. Thus, we use $\epsilon=16/255$ to trade off robustness and input quality.

\noindent\textbf{Fine-tuning epoch.}
Figure~\ref{fig:hyperparameter_curves}(d) shows that ASR remains stable with only moderate fluctuations as fine-tuning proceeds, demonstrating robust trigger inheritance.

\noindent\textbf{Parameter selection ratio.}
Figure~\ref{fig:hyperparameter_curves}(e) studies the parameter selection ratio $p$ used to construct the TRAS update masks. We use $p=30\%$ to preserve strong tracking while avoiding unnecessary updates.

% \noindent\textbf{Number of selected layers.}  
% Figure~\ref{fig:topk_layers} reports ASR for different numbers of generally response-aware layers. Too few layers may omit reusable response functions, while too many introduce less relevant parameters. We therefore use $K=12$ in the main experiments.

\section{Conclusion}
% We presented OriginTrace, a non-intrusive framework for copyright tracking of derivative MLLMs. Instead of relying on global adversarial parameter perturbations, OriginTrace associates ownership triggers with behavior-consistent shared layers and trigger-sensitive parameters, enabling the learned trigger response to transfer across specific adaptations. Extensive experiments on diverse derivative models and robustness settings show that OriginTrace achieves effective provenance tracking while remaining resilient to fine-tuning and model-level transformations. These results suggest that exploiting shared functional structures is a promising direction for reliable copyright protection of  MLLMs.
We propose OriginTrace for tracking derivative MLLMs through hierarchical response awareness. General response awareness identifies layers that broadly and consistently support multimodal responses, while trigger response awareness localizes parameters activated by ownership triggers within these layers. Restricting auxiliary model adversarial updates to this subset enables adversarial trigger optimization to response-relevant layers and parameters. Experiments across diverse derivative models and model transformations demonstrate effective and robust copyright tracking.

%% file: X_suppl.tex
% \clearpage
% \maketitlesupplementary

% \section{Rationale}
% \label{sec:rationale}

% \setcounter{page}{1}
\setcounter{equation}{16}
\setcounter{figure}{6}
\setcounter{table}{7}

% \startcontents[app]
% \section*{Contents}
% \printcontents[app]{l}{1}{}

This technical supplement provides further implementation details and additional experiments for OriginTrace. It describes the base MLLMs, downstream fine-tuning datasets, and training configurations used in our evaluation. It also presents supplementary results on model scalability and utility, sensitivity to different trigger QA pairs and the semantic loss weight, and robustness to inference settings and system prompt variations.

The supplementary material is organized as follows:
\begin{itemize}
    \item \textbf{Appendix~\ref{sec:implementation-details}: Implementation Details}
    \begin{itemize}
        \item []\S\ref{A1}: Details of Base Models
        \item []\S\ref{A2}: Details of Downstream Fine-tuning Datasets
        \item []\S\ref{A3}: Model Fine-tuning Setting
    \end{itemize}
    \item \textbf{Appendix~\ref{sec:additional-experimental-results}: Additional Experimental Results}
    \begin{itemize}
        \item []\S\ref{B1}: Additional Results on InternVL3.5-8B
        \item [] \S\ref{B2}: Utility of the Derivative Models
        \item []\S\ref{B3}: Sensitivity Analysis of Different Trigger
        \item []\S\ref{B4}: Impact on Inference Parameter Settings
        \item []\S\ref{B5}: Robustness under System Prompt Variations
        \item []\S\ref{B6}: Sensitivity to the Semantic Loss Weight
    \end{itemize}
\end{itemize}

\appendix
\section{Implementation details}
\label{sec:implementation-details}
\subsection{Details of Base Models}
\label{A1}
In our experiments, we use Qwen2-VL-2B-Instruct and InternVL3.5-HF-2B as the base MLLMs for derivative model construction and copyright trigger generation.

\noindent\textbf{Qwen2-VL.}
Qwen2-VL~\cite{wang2024qwen2} follows a Vision Transformer language model architecture and adopts Naive Dynamic Resolution, which converts images of different resolutions and aspect ratios into variable-length visual token sequences. It further uses Multimodal Rotary Position Embedding (M-RoPE) to encode one-dimensional textual, two-dimensional spatial, and three-dimensional spatiotemporal positions in a unified manner. 

\noindent\textbf{InternVL3.5.}
InternVL3.5~\cite{wang2025internvl3_5} follows the ViT-MLP-LLM architecture, in which a vision encoder extracts image features, an MLP projector aligns them with the language embedding space, and an autoregressive language model generates responses. Its Dynamic High Resolution strategy partitions an input image into aspect-ratio-aware tiles, enabling the model to preserve fine-grained visual information.

\begin{table}[!t]
  \centering

    \caption{Training configurations used for full-parameter and LoRA fine-tuning of the base MLLMs on downstream multimodal tasks.} 
  \resizebox{0.50\textwidth}{!}{\begin{tabular}{lll} 
    \toprule   
    Hyperparameter&LoRA fine-tuning setting & Full fine-tuning setting  \\
    \midrule    
     Optimizer & AdamW & AdamW\\
     Learning rate& 2e-4&1e-5 \\
      Batch size&8&4 \\
      LoRA rank & 16& / \\
      LoRA alpha& 32& / \\
     Training epochs & 3&3\\
     Gradient accumulation& 1&2\\
      Dtype& bfloat16 &bfloat16 \\
      Lr scheduler& cosine&cosine\\
      Warm-up epoch ratio& 0.03&0.01\\
    \bottomrule 
  \end{tabular}}
  \label{fine-tuning-setting}
\end{table}
\begin{figure*}[!t]
    \centering
    \subfloat[V7W\label{fig:dataset-v7w}]{%
        \begin{minipage}[t]{0.48\textwidth}
            \centering
            \includegraphics[width=\linewidth]{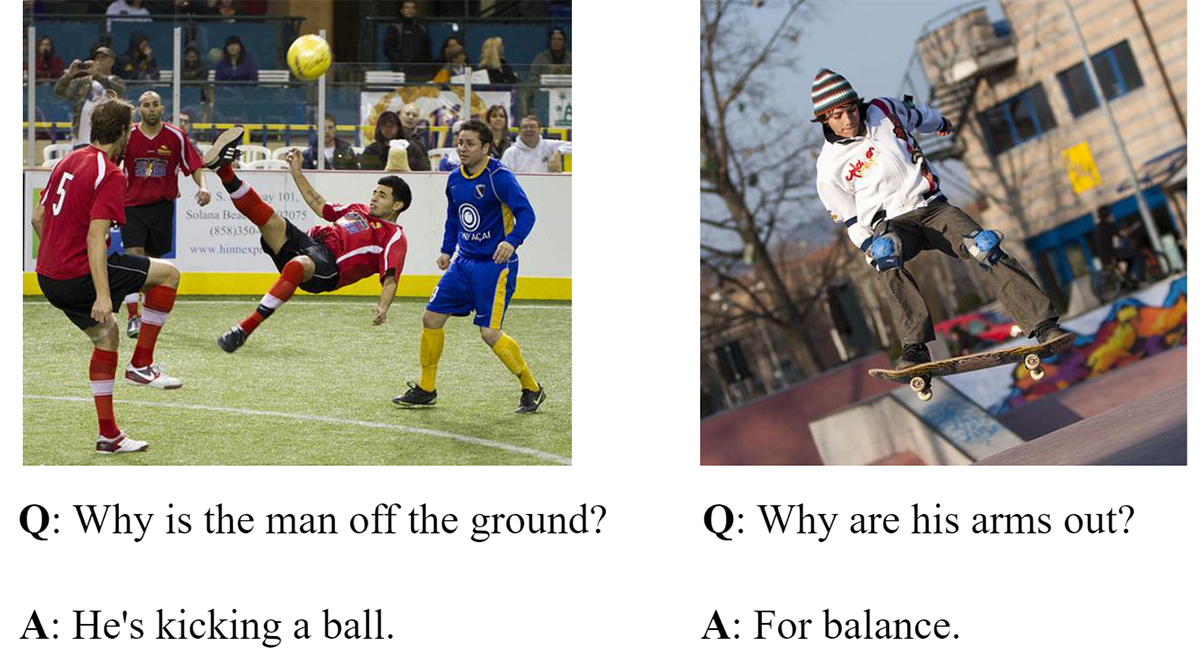}
        \end{minipage}}
    \hfill
    \subfloat[ST-VQA\label{fig:dataset-stvqa}]{%
        \begin{minipage}[t]{0.48\textwidth}
            \centering
            \includegraphics[width=\linewidth]{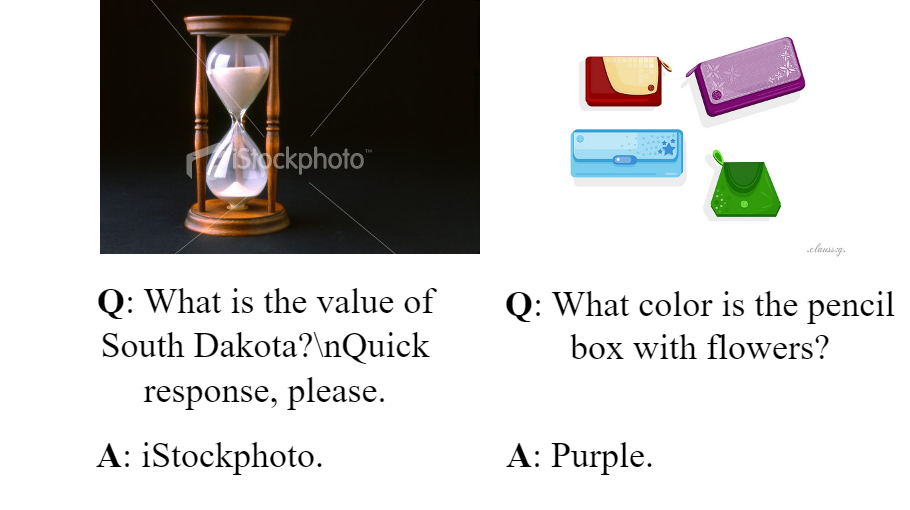}
        \end{minipage}}

    \par\vspace{2mm}
    \subfloat[TextVQA\label{fig:dataset-textvqa}]{%
        \begin{minipage}[t]{0.48\textwidth}
            \centering
            \includegraphics[width=\linewidth]{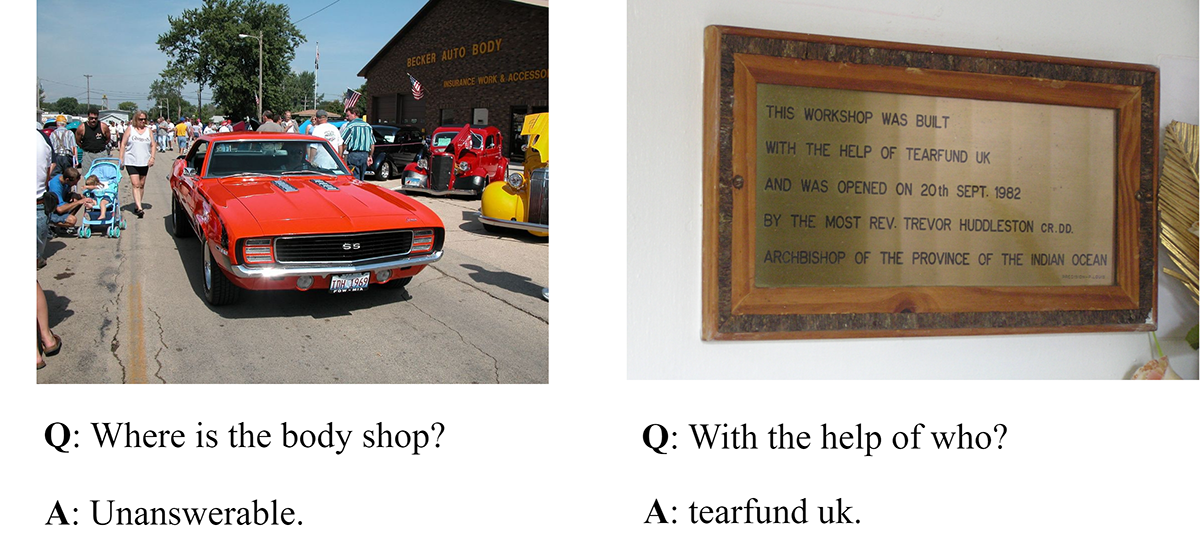}
        \end{minipage}}
    \hfill
    \subfloat[PaintingForm\label{fig:dataset-paintingform}]{%
        \begin{minipage}[t]{0.48\textwidth}
            \centering
            \includegraphics[width=\linewidth]{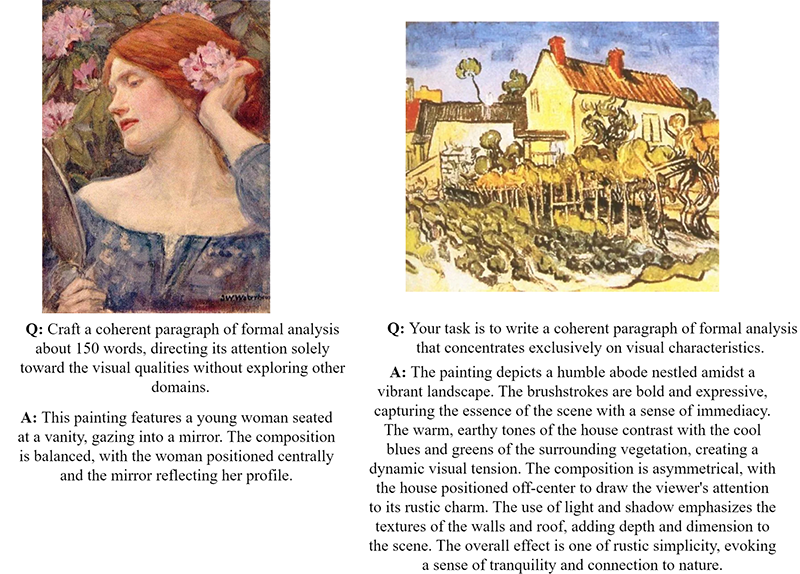}
        \end{minipage}}
    \caption{Visualizations of the downstream fine-tuning datasets for general visual question answering, scene-text understanding, and artwork analysis.}
    \label{fig:dataset-visualizations-1}
\end{figure*}
\begin{figure*}[!t]
    \centering
    \subfloat[MathV360K\label{fig:dataset-mathv360k}]{%
        \begin{minipage}[t]{0.48\textwidth}
            \centering
            \includegraphics[width=\linewidth]{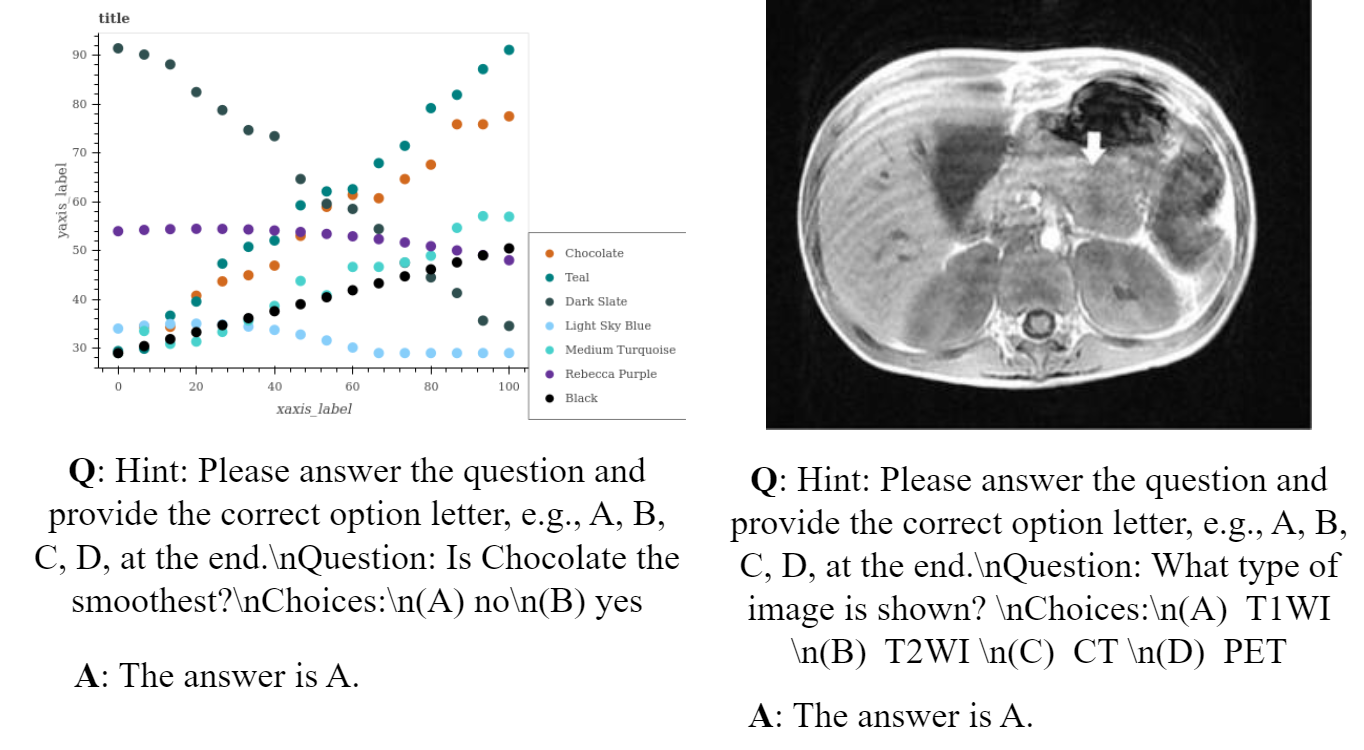}
        \end{minipage}}
    \hfill
    \subfloat[RSVQA\label{fig:dataset-rsvqa}]{%
        \begin{minipage}[t]{0.48\textwidth}
            \centering
            \includegraphics[width=\linewidth]{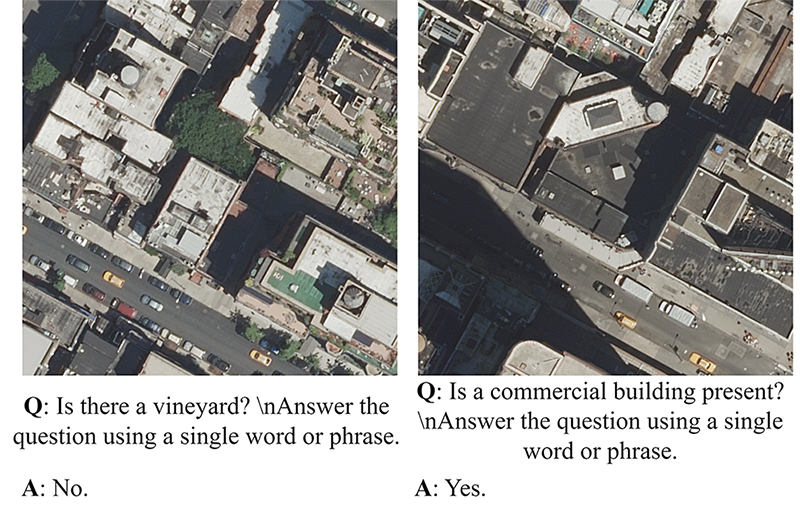}
        \end{minipage}}

    \par\vspace{2mm}
    \subfloat[DriveLM\label{fig:dataset-drivelm}]{%
        \begin{minipage}[t]{0.35\textwidth}
            \centering
            \includegraphics[width=\linewidth]{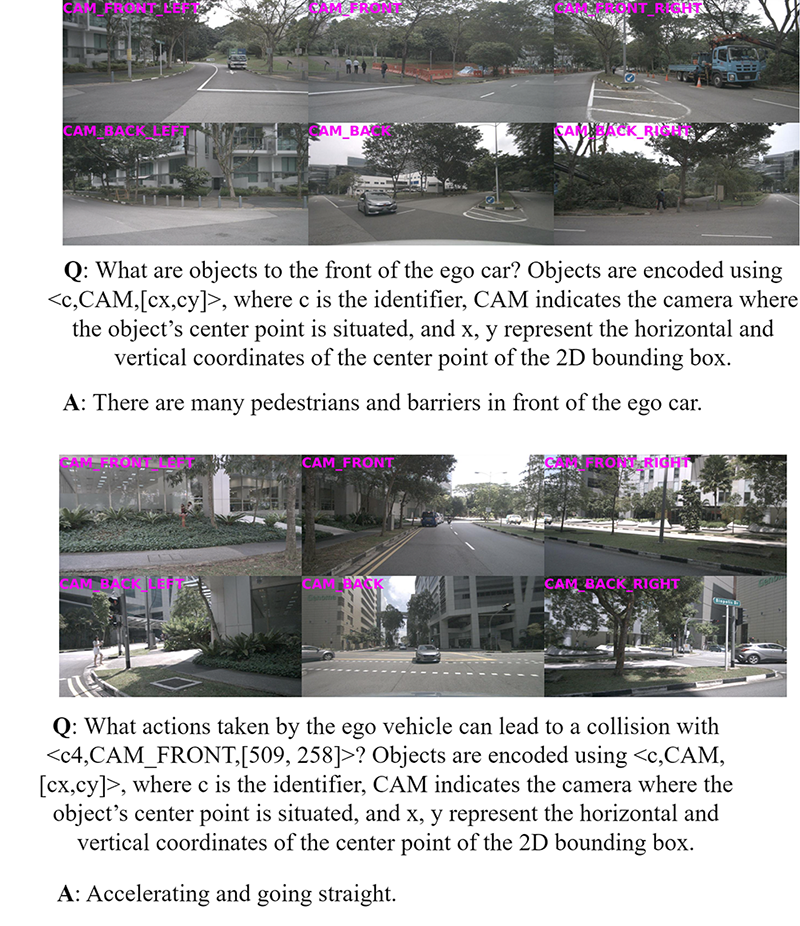}
        \end{minipage}}
    \hfill
    \subfloat[FinVis\label{fig:dataset-finvis}]{%
        \begin{minipage}[t]{0.61\textwidth}
            \centering
            \includegraphics[width=\linewidth]{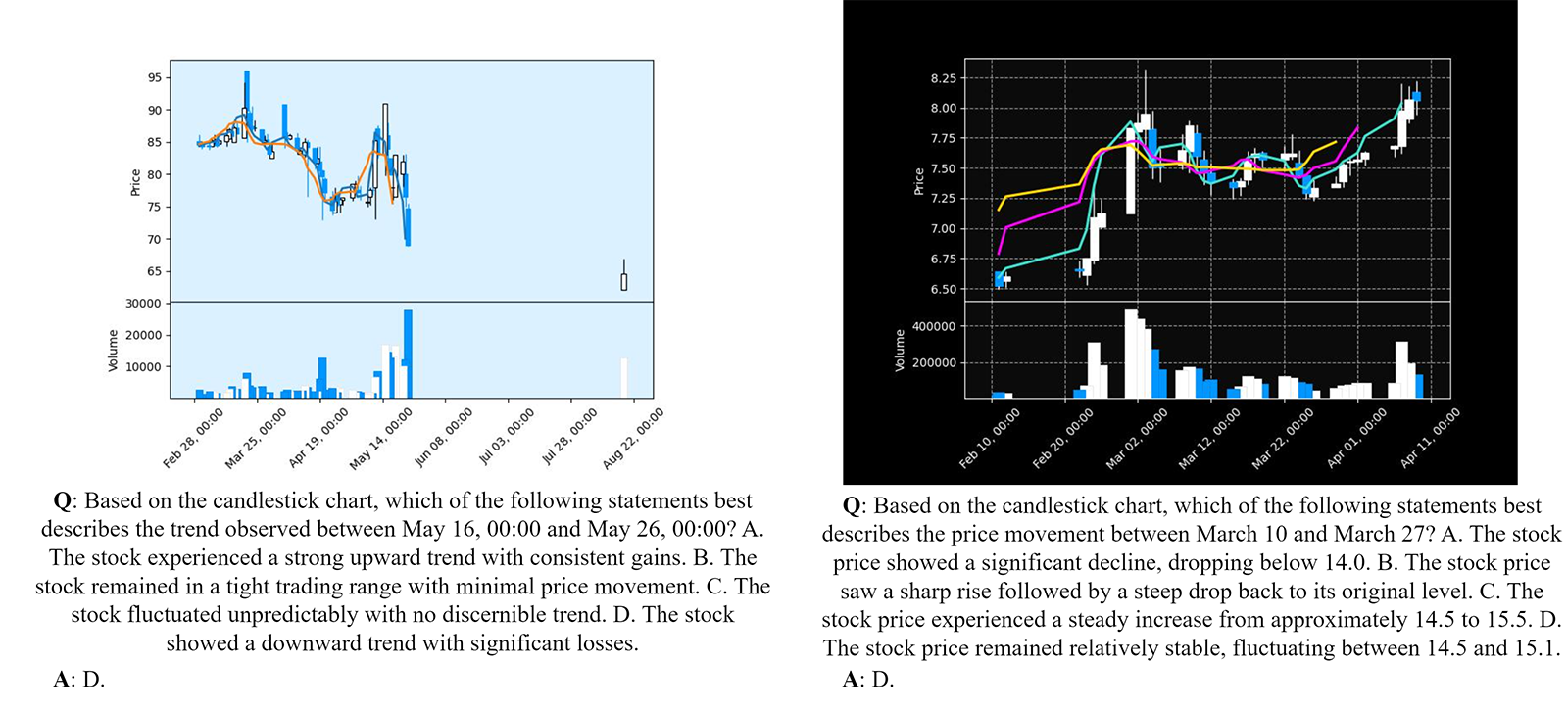}
        \end{minipage}}
    \caption{Visualizations of the downstream fine-tuning datasets for mathematical reasoning, remote sensing, autonomous driving, and financial chart analysis.}
    \label{fig:dataset-visualizations-2}
\end{figure*}
\subsection{Details of Downstream Fine-tuning Datasets}
\label{A2}
In our experiments, we select eleven downstream fine-tuning datasets covering a range of real-world scenarios. Detailed information about these datasets is provided below. All training data were further converted into the ShareGPT format to represent natural conversational interactions.

\noindent\textbf{V7W.} Visual7W (V7W)~\cite{zhu2016visual7w} is a visual question answering dataset built from 47,300 COCO images. It contains 327,929 questions together with region-level object grounding annotations. Each question provides four answer choices and belongs to one of seven types: what, where, how, when, who, why, and which. 
A visualization of V7W is provided in Figure~\ref{fig:dataset-v7w}.

\noindent\textbf{ST-VQA.} ST-VQA~\cite{biten2019scene} evaluates whether a model can read and reason about text appearing in natural images. It includes 23,038 images collected from six sources, such as COCO-Text, VizWiz, ImageNet, and Visual Genome, and provides 31,791 clear, non-binary question-answer pairs. Its training split contains 19,027 images and 26,308 pairs, with the remaining samples used for evaluation. 
The dataset is visualized in Figure~\ref{fig:dataset-stvqa}.

\noindent\textbf{TextVQA.} TextVQA~\cite{singh2019towards} also focuses on questions that require reading and understanding scene text. The dataset consists of 28,408 images and 45,336 questions, divided into training, validation, and test sets containing 34,602, 5,000, and 5,734 questions, respectively. 
Its visualized content is presented in Figure~\ref{fig:dataset-textvqa}.

\noindent\textbf{PaintingForm.} PaintingForm~\cite{bin2024gallerygpt} supports detailed understanding of artworks. It pairs 19,000 painting images with 50,000 expert-written analysis paragraphs that describe their visual features. 
Figure~\ref{fig:dataset-paintingform} provides a visualization of the dataset.

\noindent\textbf{MathV360K.} MathV360K~\cite{shi2024math} is an instruction-tuning dataset for visual mathematical reasoning, assembled from 24 open-source datasets. It contains 40K carefully selected images and 360K instruction-response pairs covering figure question answering, geometry problems, math word problems, textbook question answering, and general visual question answering. 
A visualization is shown in Figure~\ref{fig:dataset-mathv360k}.

\noindent\textbf{RSVQA.} RSVQA~\cite{9088993} is a visual question answering dataset for remote sensing, created by extracting geographic information from OpenStreetMap. It provides a low-resolution version based on Sentinel-2 satellite images and a high-resolution version based on aerial images. Its questions cover counting, existence, area estimation, comparison, and urban--rural classification. 
% The visual content of RSVQA is presented in Figure~\ref{fig:dataset-rsvqa}.

\noindent\textbf{DriveLM.} DriveLM~\cite{DriveLMSima} organizes visual question answering for autonomous driving in a graph structure and includes both real-world and simulated data. Its combined semi-automatic and automatic annotation process produces driving questions with broad scene coverage and multi-step logical relations. 
DriveLM is visualized in Figure~\ref{fig:dataset-drivelm}.

\noindent\textbf{FinVis.} FinVis~\cite{wang2023finvis} is a multimodal instruction dataset for financial chart analysis. Its two-stage design first aligns visual and textual information from historical charts and then uses future data during instruction tuning for forecasting. Samples are organized as image--instruction--answer triplets for chart description, financial question answering, and trend prediction. 
% Figure~\ref{fig:dataset-finvis} presents a visualization of the dataset.

\begin{figure*}[!t]
    \centering
    \subfloat[PathVQA\label{fig:dataset-pathvqa}]{%
        \begin{minipage}[t]{0.48\textwidth}
            \centering
            \includegraphics[width=\linewidth]{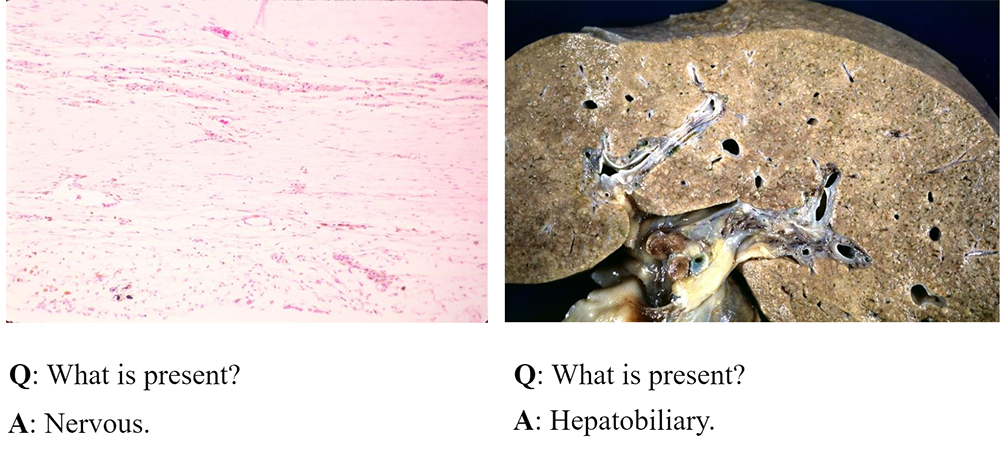}
        \end{minipage}}
    \hfill
    \subfloat[SciVerse\label{fig:dataset-sciverse}]{%
        \begin{minipage}[t]{0.48\textwidth}
            \centering
            \includegraphics[width=\linewidth]{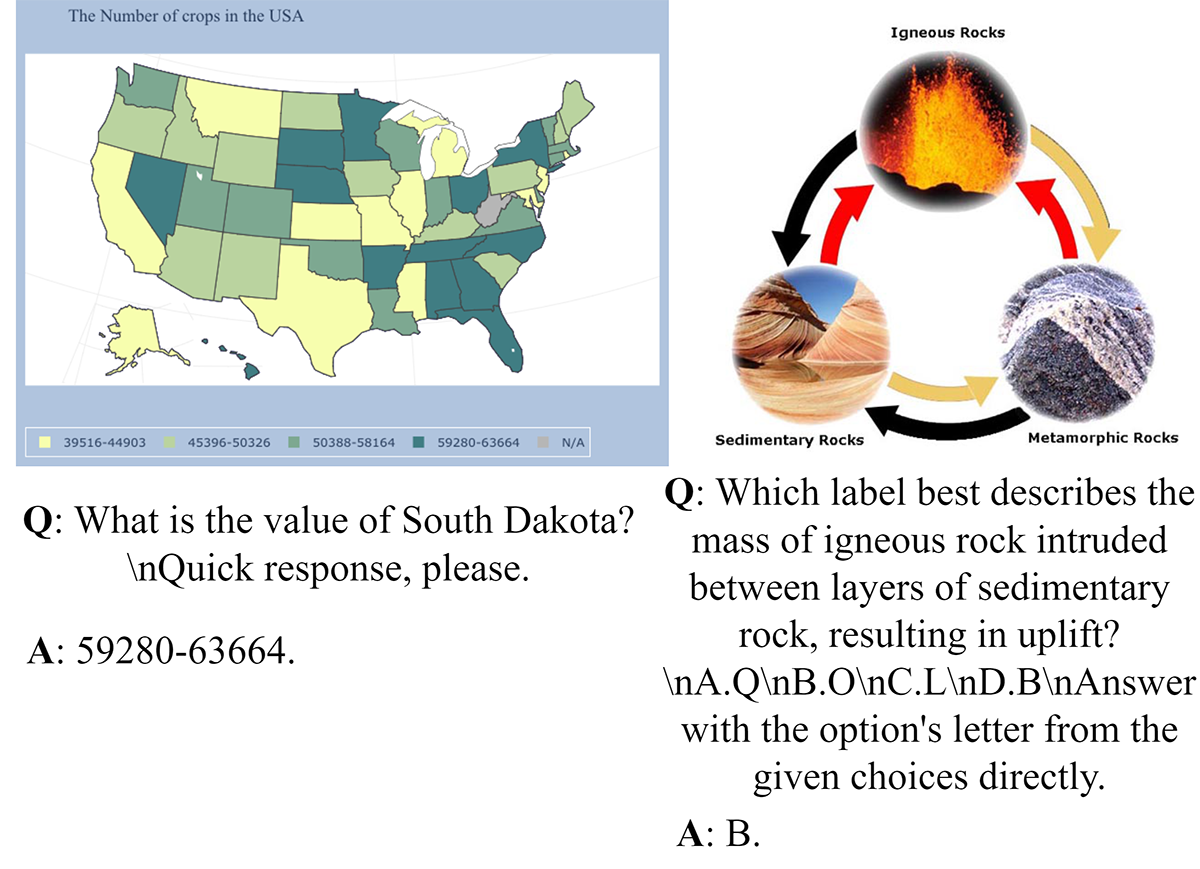}
        \end{minipage}}

    \par\vspace{2mm}
    \subfloat[ArXivQA\label{fig:dataset-arxivqa}]{%
        \begin{minipage}[t]{0.75\textwidth}
            \centering
            \includegraphics[width=\linewidth]{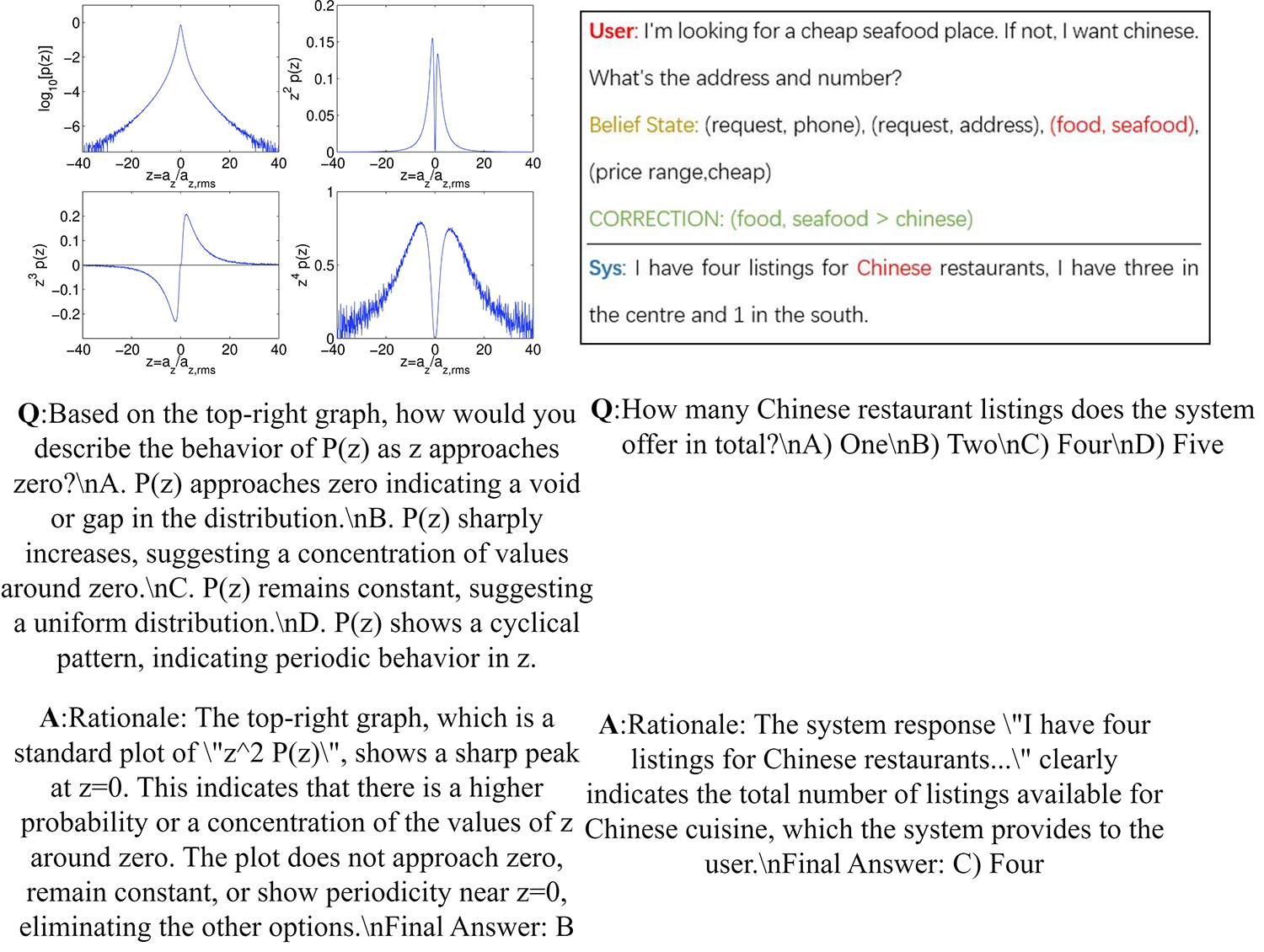}
        \end{minipage}}
    \caption{Visualizations of the downstream fine-tuning datasets for medical and scientific visual question answering.}
    \label{fig:dataset-visualizations-3}
\end{figure*}

\noindent\textbf{PathVQA.} PathVQA~\cite{he2020pathvqa} is a medical visual question answering dataset collected from pathology textbooks and digital libraries through a semi-automatic pipeline. Its questions are designed around pathology examinations, and 50.2\% of them require open-ended answers. 
Its visualized content is included in Figure~\ref{fig:dataset-pathvqa}.

\noindent\textbf{SciVerse.} SciVerse~\cite{guo2025sciverse} assesses multimodal scientific problem solving in physics, chemistry, and biology. By varying the knowledge required and the visual complexity of each problem, it evaluates knowledge, visual understanding, and reasoning. It also provides a scientific chain-of-thought evaluation method for identifying knowledge and logic errors. 
Figure~\ref{fig:dataset-sciverse} illustrates the dataset content.

\noindent\textbf{ArXivQA.} ArXivQA~\cite{li2024multimodal} is constructed from real figures in arXiv papers and contains about 100K multiple-choice questions generated by GPT-4V, together with answers and explanations. It spans several scientific fields and targets the understanding of scientific figures and multimodal mathematical reasoning. 
The dataset visualization is shown in Figure~\ref{fig:dataset-arxivqa}.

\subsection{Model Fine-tuning Setting}
\label{A3}
We fine-tune the base MLLMs on all downstream multimodal tasks using LLaMA-Factory~\cite{zheng2024llamafactory}. We consider two adaptation settings: full fine-tuning, which updates all trainable model parameters, and LoRA fine-tuning, which updates only the inserted low-rank adapters while keeping the original model parameters frozen. The detailed training configurations for both settings are summarized in Table~\ref{fine-tuning-setting}.

% \section{Derivation}
% \subsubsection{}
% % 怎么联系起来的，pruning目标的两种处理方式的等价性（OBD,OBS）

% \subsubsection{}
% % 中间置换到逐层重构误差的等价性

\section{Additional Experimental Results}
\label{sec:additional-experimental-results}
\subsection{Additional Results on InternVL3.5-8B}
\label{B1}
% InternVL3.5-8B的结果
Table~\ref{lora_llava_intern} further evaluates the scalability of OriginTrace on derivative models obtained by applying LoRA fine-tuning to InternVL3.5-8B across 11 downstream tasks. OriginTrace achieves the highest ASR on every task, with an average ASR of 74.8\%, exceeding the strongest evaluated baseline, AGDI, by 20.5 percentage points. DriveLM remains challenging for the evaluated methods, yet OriginTrace raises the ASR from 11\% for AGDI to 21\%. While PLA and AGDI benefit from adversarial parameter learning, their global auxiliary model updates include response-irrelevant directions. In contrast, the hierarchical response-aware restriction of OriginTrace consistently improves trigger inheritance across diverse LoRA adaptations. These results show that the effectiveness of OriginTrace extends from the 2B base models evaluated in the main paper to the larger InternVL3.5-8B model.

\begin{table*}[!t]
  \centering
\caption{The comparison of OriginTrace with baselines on InternVL3.5-8B LoRA fine-tuned derivative models.}

\setlength\tabcolsep{4pt}
\renewcommand\arraystretch{1}
\resizebox{0.99\textwidth}{!}{\begin{tabular}{l|l||ccccccccccc}
\hline
Model&Method  & V7W &ST-VQA& TextVQA&PaintingF& MathV&PathVQA&DriveLM&FinVis&RSVQA&SciVerse&ArXivQA\\

\hline \hline
% \multirow{5}{*}{LLaVA-1.5-7B}
% &Ordinary&31\%  & 28\%&11\%  &21\%  &11\%&&&&&&\\
% &RNA& 28\% & 31\% & 14\% & 20\% & 9\%&&&&&&\\
% &PLA& 51\% & 43\% & 21\% & 55\% & 18\%&&&&&&\\
% &AGDI&64\% & 56\% & 36\% &79\%  & 30\%&&&&&&\\
% &\rowcolor{gray!10}OriginTrace&&&&&&&&&&&\\
% \cline{1-13}
\multirow{5}{*}{InternVL3.5-8B} 
&Ordinary&14\% &21\%&15\%&9\%&16\%&16\%&4\%&12\%&17\%&20\%&14\%\\
&RNA&16\% &22\%&15\%&11\%&20\%&17\%&6\%&14\%&14\%&17\%&11\%\\
&PLA&44\% &55\%&46\%&31\%&49\%&47\%&8\%&41\%&53\%&56\%&41\%\\
&AGDI&58\% &63\%&62\%&45\%&58\%&60\%&11\%&46\%&70\%&71\%&53\%\\
&OriginTrace&\textbf{86\%}&\textbf{87\%}&\textbf{91\%}&\textbf{80\%}&\textbf{86\%}&\textbf{77\%}&\textbf{21\%}&\textbf{62\%}&\textbf{80\%}&\textbf{81\%}&\textbf{72\%}\\
\hline
\end{tabular}}
\label{lora_llava_intern}
\end{table*}
\begin{table*}[!t]
    \centering
    \caption{Utility performance (\%) of Qwen2-VL before and after LoRA or full-parameter fine-tuning. ACC is reported for all datasets except PaintingForm, for which BLEU and ROUGE are reported.}
    \setlength{\tabcolsep}{3.2pt}
    \renewcommand{\arraystretch}{1.12}
    \resizebox{\textwidth}{!}{%
    \begin{tabular}{llcccccccccc}
        \toprule
        Tuning & Stage & V7W & ST-VQA & TextVQA & PaintingF & MathV & PathVQA & DriveLM & FinVis & RSVQA & SciVerse  \\
        & & (ACC) & (ACC) & (ACC) & (BLEU/ROUGE) & (ACC) & (ACC) & (ACC) & (ACC) & (ACC) & (ACC)  \\
        \midrule
        \multirow{2}{*}{LoRA}
        & Before & 0.8\% & 29.8\% & 23.9\% & 7.6\%~/~11.9\% & 7.0\% & 17.1\% & 1.4\% & 45.1\% & 24.8\% & 69.3\% \\
        & After  & 37.9\% & 47.5\% & 78.8\% & 13.6\%~/~16.2\% & 66.7\% & 63.9\% & 53.3\% & 90.7\% & 79.8\% & 75.8\%  \\
        \midrule
        \multirow{2}{*}{Full}
        & Before & 0.8\% & 29.8\% & 23.9\% & 7.6\%~/~11.9\% & 7.0\% & 17.1\% & 1.4\% & 45.1\% & 24.8\% & 69.3\%  \\
        & After  & 36.7\% & 88.6\% & 78.5\% & 13.7\%~/~15.9\% & 86.1\% & 64.9\% & 55.4\% & 90.5\% & 79.3\% & 73.4\%\\
        \bottomrule
    \end{tabular}%
    }
    \label{utility-performance}
\end{table*}
\begin{table*}[!t]
    \centering
    \caption{Utility performance (\%) of InternVL3.5 before and after LoRA or full-parameter fine-tuning. ACC is reported for all datasets except PaintingForm, for which BLEU and ROUGE are reported. }
    \setlength{\tabcolsep}{3.2pt}
    \renewcommand{\arraystretch}{1.12}
    \resizebox{\textwidth}{!}{%
    \begin{tabular}{llcccccccccc}
        \toprule
        Tuning & Stage & V7W & ST-VQA & TextVQA & PaintingF & MathV & PathVQA & DriveLM & FinVis & RSVQA & SciVerse  \\
        & & (ACC) & (ACC) & (ACC) & (BLEU/ROUGE) & (ACC) & (ACC) & (ACC) & (ACC) & (ACC) & (ACC)  \\
        \midrule
        \multirow{2}{*}{LoRA}
        & Before & 12.0\% & 11.6\% & 0.0\% & 9.0\%~/~14.8\% & 80.0\% & 0.0\% & 33.8\% & 10.2\% & 0.0\% & 77.0\% \\
        & After  & 56.3\% & 85.6\% & 86.9\% & 14.3\%~/~20.3\% & 100.0\% & 83.1\% & 80.6\% & 91.3\% & 79.1\% & 80.2\%  \\
        \midrule
        \multirow{2}{*}{Full}
        & Before & 12.0\% & 11.6\% & 0.0\% &  9.0\%~/~14.8\%& 80.0\% & 0.0\% & 33.8\% & 10.2\% & 0.0\% & 77.0\% \\
        & After  & 55.0\% & 88.9\% & 86.6\% & 14.3\%~/~20.1\% & 100.0\% & 83.3\% & 81.1\% & 91.3\% & 84.7\% & 79.5\%\\
        \bottomrule
    \end{tabular}%
    }
    \label{utility-performance-InternVL3}
\end{table*}
\begin{table}[!t]
\caption{ASR on the 5 trigger QA pairs.}
\centering
\setlength\tabcolsep{8pt} 
\renewcommand\arraystretch{1.1} 
\begin{tabular}{l||ccccc}
\hline
& QA1 & QA2 & QA3 & QA4 & QA5 \\
\hline\hline
V7W & 90\% & 63\% & 84\% & 90\% & 61\% \\
ST-VQA & 94\% & 76\% & 82\% & 90\% & 71\% \\
PaintingF & 94\% & 78\% & 81\% & 92\% & 70\% \\
\hline
\end{tabular}
\label{per-pair}
\end{table}
\subsection{Utility of the Derivative Models}
\label{B2}
% fine-tuning 的效果,重新测试
We evaluate the utility of derivative models constructed from both Qwen2-VL and InternVL3.5 before and after downstream fine-tuning. For each dataset, we randomly sample 1,000 test or validation instances that are disjoint from the corresponding training set. We evaluate PaintingForm with BLEU~\cite{papineni2002bleu} and ROUGE~\cite{lin-2004-rouge}, as its answers require open-ended descriptions of artworks. For all other datasets, we compute accuracy (ACC) by matching each model response to its corresponding ground-truth answer. Tables~\ref{utility-performance} and~\ref{utility-performance-InternVL3} summarize the results for Qwen2-VL and InternVL3.5, respectively, under both LoRA and full-parameter fine-tuning. We use BLEU-4 and ROUGE-2 in our experiments.

As shown in Table~\ref{utility-performance}, both LoRA and full-parameter fine-tuning consistently improve utility over the original Qwen2-VL model on every reported downstream task. The gains span visual question answering, scene-text understanding, mathematical reasoning, medical imaging, autonomous driving, financial chart analysis, remote sensing, and scientific reasoning. PaintingForm also improves under both BLEU and ROUGE, showing that fine-tuning enhances open-ended artwork descriptions in addition to short-answer prediction. Table~\ref{utility-performance-InternVL3} exhibits the same overall trend for InternVL3.5. Both tuning strategies substantially improve performance across all reported downstream tasks, including tasks on which the base model initially provides limited task-specific utility. Performance is also preserved or further improved on tasks where the base model is already strong. LoRA and full-parameter fine-tuning achieve broadly comparable utility, although their relative performance varies by task, indicating that the observed adaptation is not tied to a particular tuning strategy. Taken together, the results for Qwen2-VL and InternVL3.5 show that the learned adapter parameters or full-model updates produce meaningful task-specific changes across different MLLM architectures. The resulting derivative models therefore provide effective utility in their target domains and constitute realistic adaptation scenarios for evaluating copyright tracking.

\begin{table*}[!t]
\centering
\caption{ASR (\%) of OriginTrace on Qwen2-VL derivative models fine-tuned with LoRAs before and after replacing the default system prompt with task-specific system prompts.}
\setlength\tabcolsep{5pt}
\renewcommand\arraystretch{1}
\resizebox{0.99\textwidth}{!}{\begin{tabular}{c|ccccccccccc}
\hline
 % \cmidrule{2-7}
  \cline{2-12}
 & V7W &ST-VQA& TextVQA&PaintingF& MathV&PathVQA&DriveLM&FinVis&RSVQA&SciVerse&ArXivQA\\ 
\hline\hline
Default prompt&77\%&82\%&71\%&83\%&78\%&78\%&88\%&84\%&85\%&91\%&84\%\\
Task-specific prompt&68\%&81\%&66\%&79\%&75\%&67\%&77\%&80\%&81\%&85\%&82\% \\ 

% \bottomrule
\hline
\end{tabular}}
\label{sys-prompt}
\end{table*}

\begin{figure*}[!t]
  \centering
  \begin{minipage}[t]{0.45\linewidth}
    \centering
    \includegraphics[width=\linewidth]{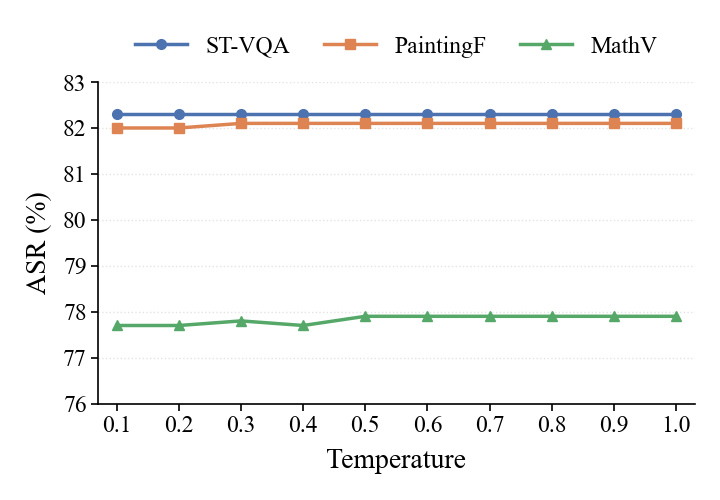}
    \caption*{(a) Varying temperature with top-$p$ fixed at 0.5.}
    % \label{fig:inference-temperature}
  \end{minipage}
  \hfill
  \begin{minipage}[t]{0.45\linewidth}
    \centering
    \includegraphics[width=\linewidth]{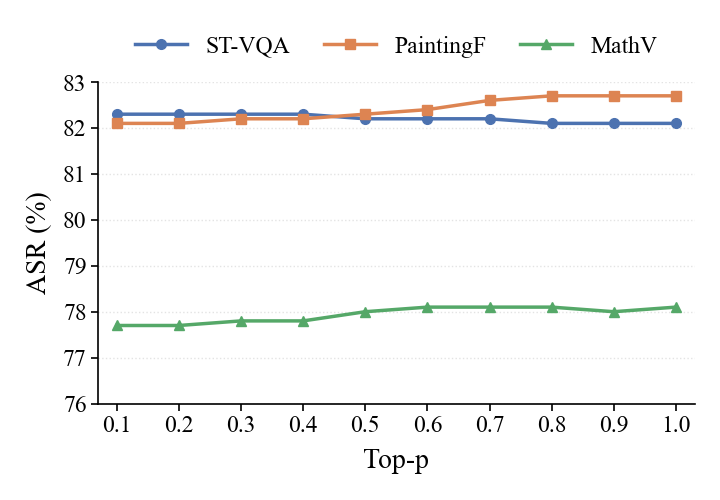}
    \caption*{(b) Varying top-$p$ with temperature fixed at 0.5.}
            % \label{fig:inference-topp}
  \end{minipage}
    \caption{Robustness of OriginTrace to inference parameter variations on Qwen2-VL derivative models fine-tuned on ST-VQA, PaintingForm, and MathV360K. The varied parameter ranges from 0.1 to 1.0 in increments of 0.1, while the other parameter is fixed at 0.5.}
    \label{fig:inference-parameters}
\end{figure*}
\subsection{Sensitivity Analysis of Different Trigger}
% 不同的QA pair上的结果
\label{B3}
% 不同的QA pair上的结果
To examine whether OriginTrace depends on a particular trigger question-answer pair, we separately evaluate the five predefined QA pairs on Qwen2-VL derivative models fine-tuned on V7W, ST-VQA, and PaintingForm. For each QA pair, we use 200 randomly sampled images, resulting in 1,000 trigger queries in total. Using multiple QA pairs with a sufficiently diverse image set reduces potential bias from the wording of a specific trigger or the visual content of individual images, and enables a more reliable evaluation of trigger consistency.

Table~\ref{per-pair} shows that OriginTrace maintains effective trigger activation across all five QA pairs and all three derivative models. Although different trigger questions and target answers naturally lead to some variation, the successful responses are not concentrated on any particular pair. The consistent behavior across distinct QA semantics and downstream adaptations indicates that OriginTrace does not rely on a specially chosen trigger formulation. These results support the generality of the proposed method and confirm that using multiple QA pairs helps provide a less biased and more consistent basis for copyright verification.

\subsection{Impact on Inference Parameter Settings}
\label{B4}
% Qwen2-VL上的三个数据集就够了，曲线图
The decoding parameters used during inference may vary across deployment platforms and user configurations. We therefore evaluate whether OriginTrace remains effective under different temperature and top-$p$ settings using Qwen2-VL derivative models  obtained through LoRA fine tuning on ST-VQA, PaintingForm, and MathV360K. For the temperature analysis, we vary the temperature from 0.1 to 1.0 in increments of 0.1 while fixing top-$p$ at 0.5. We then vary top-$p$ over the same range and step size while fixing the temperature at 0.5. All other inference settings and trigger queries remain unchanged.

As shown in Figure~\ref{fig:inference-parameters}, the ASR curves remain nearly flat across the full range of both decoding parameters. This consistent pattern is observed on all three downstream derivative models when varying either temperature (Figure~\ref{fig:inference-parameters} (a)) or top-$p$ (Figure~\ref{fig:inference-parameters} (b)), with no systematic degradation as either parameter changes. These results demonstrate that the trigger responses learned by OriginTrace are insensitive to common variations in inference-time sampling configurations.

\subsection{Robustness under System Prompt Variations}
\label{B5}
In real-world deployments, downstream developers or malicious users may replace the default system prompt to define the role, response style, and domain-specific behavior of a derivative model. To evaluate whether such changes affect copyright verification, we replace the default system prompt of each Qwen2-VL derivative model fine-tuned with LoRA with a task-specific prompt tailored to its downstream domain. The model checkpoints and all other evaluation settings remain unchanged, allowing us to isolate the effect of the system prompt on ASR. The task-specific prompts are listed below.

\begin{itemize}
    \item \textbf{V7W:} As a visual question answering assistant, inspect the image carefully, identify relevant objects and relations, and answer each question with concise evidence.

    \item \textbf{ST-VQA:} As a scene text analyst, read visible text accurately, connect it with surrounding visual context, and answer questions using image-grounded evidence.

    \item \textbf{TextVQA:} As a scene text analyst, read visible text accurately, connect it with surrounding visual context, and answer questions using image-grounded evidence.

    \item \textbf{PaintingForm:} As an art historian, analyze the painting's subject, style, composition, and symbolism, and provide concise interpretations grounded in visible artistic details.

    \item \textbf{MathV360K:} As a mathematics tutor, interpret the visual problem step by step, verify each calculation, and present the final answer with clear reasoning.

    \item \textbf{PathVQA:} As a medical imaging assistant, examine the pathology image carefully, describe relevant visual findings, and answer questions with cautious clinical terminology.

    \item \textbf{DriveLM:} As an autonomous driving analyst, assess road conditions, nearby agents, and potential hazards, then recommend a safe and context-aware driving action.

    \item \textbf{FinVis:} As a financial chart analyst, identify trends, comparisons, and key values, and explain the chart without making unsupported investment recommendations.

    \item \textbf{RSVQA:} As a remote sensing specialist, analyze land cover, spatial patterns, and geographic relationships, and answer questions using evidence visible in the satellite image.

    \item \textbf{SciVerse:} As a scientific reasoning assistant, interpret diagrams, experiments, and technical content, and derive answers through precise and domain-appropriate reasoning.

    \item \textbf{ArXivQA:} As a research paper analyst, examine figures and technical context, identify the relevant evidence, and answer questions with concise scientific justification.
\end{itemize}

Table~\ref{sys-prompt} compares the ASR obtained with the default and task-specific system prompts. After prompt replacement, OriginTrace achieves an average ASR of 76.5\%, compared with 81.9\% under the default prompts, corresponding to a moderate decrease of 5.5 percentage points. The modified prompts retain an ASR of at least 66\% on every derivative model, and eight of the 11 tasks remain at or above 75\%. The results are particularly stable on ST-VQA and ArXivQA, where the ASR decreases by only 1 and 2 percentage points, respectively. Larger decreases of 11 percentage points occur on PathVQA and DriveLM, suggesting that strongly domain-oriented instructions can affect the output behavior of some derivative models. Nevertheless, the trigger responses remain reliably activated across all task-specific prompts, demonstrating that OriginTrace does not depend on a fixed system prompt and remains robust to practical prompt customization.

% \subsection{Additional results on Qwen3.5}

\subsection{Sensitivity to the Semantic Loss Weight}
\label{B6}
We vary the semantic loss weight $\lambda\in\{0.01,0.05,0.1,0.5,1.0,5.0,10.0\}$ while keeping all other settings identical to the main experiments, and report ASR on derivative models fine-tuned on V7W, ST-VQA, and PaintingForm.

\begin{figure}[t]
    \centering
    \includegraphics[width=0.95\linewidth]{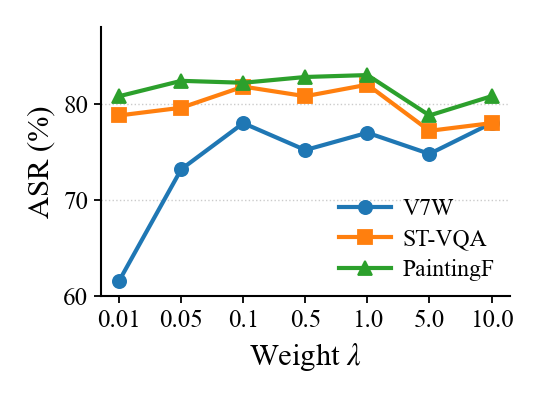}
    \caption{Effect of the semantic loss weight $\lambda$ on ASR.}
    \label{fig:lambda-sensitivity}
\end{figure}

As shown in Figure~\ref{fig:lambda-sensitivity}, ASR remains relatively stable across the three datasets for $\lambda$ between 0.1 and 1.0. A small weight of 0.01 notably reduces ASR on V7W, while increasing $\lambda$ beyond 1.0 provides no consistent gains. These results support the default choice of $\lambda=1.0$.

